\pdfoutput=1
\documentclass{article}
\usepackage{iclr2027_conference,times}

\usepackage[utf8]{inputenc}
\usepackage[T1]{fontenc}
\usepackage{hyperref}
\usepackage{url}
\usepackage{booktabs}
\usepackage{amsfonts}
\usepackage{nicefrac}
\usepackage{microtype}
\usepackage{xcolor}

\usepackage{graphicx}
\usepackage{amsmath}
\usepackage{amsthm}
\usepackage{caption}
\usepackage{subcaption}
\usepackage{amssymb}
\usepackage{adjustbox}
\usepackage{multirow}
\usepackage{enumitem}
\usepackage{tikz}
\usetikzlibrary{shapes.geometric, arrows.meta, positioning, calc, fit, backgrounds, decorations.pathreplacing}

\usepackage{wrapfig}
\usepackage{placeins}
\usepackage[toc,page,title]{appendix}
\usepackage[noend]{algpseudocode}
\usepackage{algorithm}
\usepackage{booktabs}
\usepackage{graphicx}
\usepackage{xspace}
\usepackage{adjustbox}
\usepackage[most]{tcolorbox}

\usepackage{bm,bbm}
\usepackage{multirow}
\usepackage{color}
\usepackage{enumitem}
\usepackage{amsmath}
\usepackage{amssymb}
\usepackage{mathtools}
\usepackage{amsthm}
\usepackage{dsfont}
\usepackage{comment}

\usepackage{listings}
\usepackage{xcolor}

\definecolor{codegreen}{rgb}{0,0.6,0}
\definecolor{codegray}{rgb}{0.5,0.5,0.5}
\definecolor{codepurple}{rgb}{0.58,0,0.82}
\definecolor{backcolour}{rgb}{0.97,0.97,0.97}

\lstdefinestyle{mystyle}{
    backgroundcolor=\color{backcolour},   
    commentstyle=\color{codegreen}\itshape,
    keywordstyle=\color{blue}\bfseries,
    numberstyle=\tiny\color{codegray},
    stringstyle=\color{codepurple},
    basicstyle=\ttfamily\footnotesize, 
    xleftmargin=20pt, 
    framexleftmargin=15pt,  
    breakatwhitespace=false,         
    breaklines=true, 
    captionpos=b,         
    keepspaces=true,                 
    numbers=left,     
    numbersep=5pt,                  
    showspaces=false,                
    showstringspaces=false,
    showtabs=false,                  
    tabsize=4,
    frame=single,             
    rulecolor=\color{black!30}  
}

\DeclareMathOperator*{\argmax}{arg\,max}

\newcommand{\tool}{LOGIC}

\usepackage{array}
\usepackage{needspace}

\title{Code as Policies via \\ Geometry-Conditioned Evolution}

\author{%
  Yuanlin Duan\\
  Rutgers University\\
  \texttt{yd374@rutgers.edu} \\
    \And
  Wensen Mao \\
  Rutgers University \\
  \texttt{wm300@cs.rutgers.edu} \\
  \And
  He Zhu \\
  Rutgers University \\
  \texttt{hz375@cs.rutgers.edu} \\
}

\iclrfinalcopy
\begin{document}

\maketitle
\lhead{Preprint}

\begin{abstract}
Synthesizing robot-control programs from language requires geometric information that object poses alone do not provide, including functional directions and interaction locations. We introduce LOGIC, a geometry-conditioned policy synthesis framework that maps task instructions to a search space structured around geometric hypotheses and task-relevant control parameters. For each hypothesis, an LLM constructs an execution plan, identifies the parameters needed to carry it out, and generates parameterized control programs. Environment rollouts guide both parameter optimization and selection among hypothesis-conditioned programs. Execution feedback also refines the search space itself: failures guide revisions to the geometric hypotheses and task-relevant parameterizations that define subsequent policy candidates. New programs are then generated and optimized within this revised space. This combination of search-space construction, execution-based optimization, and feedback-driven refinement enables the synthesis of policies that compute end-effector poses and gripper commands without predefined task-level skill APIs. Experiments across manipulation and tool-use tasks, using both simulator-provided geometry and geometry estimated from RGB-D observations, show substantial improvements over code-as-policies and evolutionary baselines. 
\end{abstract}

\section{Introduction}
\label{Sec:Intro}

Robotic manipulation has advanced rapidly through vision-language-action (VLA) models such as OpenVLA and $\pi_0$~\citep{kim2024openvla,black2024pi0}, hierarchical systems such as Hi Robot~\citep{shi2025hirobot}, and modular perception--control approaches such as ReKep~\citep{huang2024rekep}. Recent evaluations of GPT-6 Astra further demonstrate manipulation through language-model-generated end-effector commands~\citep{menon2026astra}. Yet successful executions alone provide limited assurance that a robot will behave reliably across objects, configurations, and repeated deployments. Failures may arise from incorrect geometric assumptions, poorly chosen action parameters, or even hazardous instructions~\citep{robey2024jailbreaking,sun2026roboharm}. Dependable deployment therefore calls for policies whose assumptions can be inspected, failures diagnosed, and behavior systematically tested before reuse.

\textbf{Code as policies offers a complementary route}: an LLM synthesizes an executable controller that can be inspected and reused~\citep{liang2023code,singh2022progprompt}. Its branches, geometric computations, and parameters provide concrete targets for review, testing, and correction~\citep{bosio2025interpretable}. A synthesized policy can react to new observations without generating a new action through the LLM at every step, amortizing synthesis cost across executions. Such programs can also use learned perception to extract object information from real-world images.

Producing such a controller becomes challenging when observations leave task-relevant geometry unspecified. Without task-level APIs such as \texttt{grasp(cup)} or \texttt{open(drawer)}, a program must compute end-effector poses and gripper commands itself. Yet object poses do not identify functional directions or interaction locations: using a hockey stick requires deciding which direction points toward its head and how far along the shaft to grasp; opening a door requires assumptions about its hinge and opening motion. These interpretations and numerical choices are coupled, so errors in either can invalidate the resulting actions.

Execution feedback provides a way to evaluate these choices and improve the resulting programs. Methods such as FunSearch~\citep{romera2024mathematical}, Evolution of Heuristics~\citep{liu2024evolution}, AlphaEvolve~\citep{novikov2025alphaevolve}, and MLES~\citep{hu2025multimodal} guide program generation by measured performance, while numerical optimization further supports control-policy synthesis~\citep{bosio2025combining}. However, when task-relevant geometry remains implicit, semantic interpretations and parameterization are entangled in the code. Numerical tuning explores only the parameters already exposed; revising geometric assumptions or introducing missing parameters requires further program generation. This can make low-level policy search inefficient under limited rollout budgets.

Rather than focusing solely on generating or evolving individual programs, we introduce \tool{} to \emph{construct, search, and refine a structured space of control programs}. The LLM \emph{constructs} this space around geometric hypotheses, using anticipatory planning to identify the control parameters needed under each. The framework \emph{searches} this space by generating hypothesis-conditioned programs and using rollouts to optimize their parameters and select candidates by task success. Failure feedback then guides revisions to the hypotheses and parameterizations, \emph{refining} the space from which subsequent programs are generated.

We evaluate \tool{} on tasks from RLBench~\citep{james2020rlbench}, Robosuite~\citep{zhu2020robosuite}, and LIBERO~\citep{liu2023libero} using simulator-provided states or geometry estimated from RGB-D observations. Results show substantial gains over the evaluated baselines, with ablations supporting geometric branching, explicit parameter identification, and feedback-driven refinement.

\section{Motivation}
\label{Sec:motivation}

Low-level control requires geometric information beyond an object's observed placement. Sparse state interfaces in manipulation environments commonly provide object positions and orientation quaternions~\citep{gu2023maniskill2,james2020rlbench}. A 6D pose specifies a position $p \in \mathbb{R}^3$ and quaternion $q \in \mathbb{H}$ mapping an object-local frame to the world frame, but does not identify functional directions or interaction locations. An estimated center likewise leaves the placement of handles and hinges, and the resulting opening motion, ambiguous.

Generating a controller from these observations therefore involves two coupled choices: how to interpret the task-relevant geometry and which control parameters and values that interpretation requires. \tool{} makes these choices explicit through geometric hypotheses and associated parameterizations, defining a structured space of control programs that execution feedback can search and reshape.

\begin{wrapfigure}{r}{0.5\textwidth}
\vspace{-8pt}
  \centering
    \includegraphics[width=0.5\textwidth]{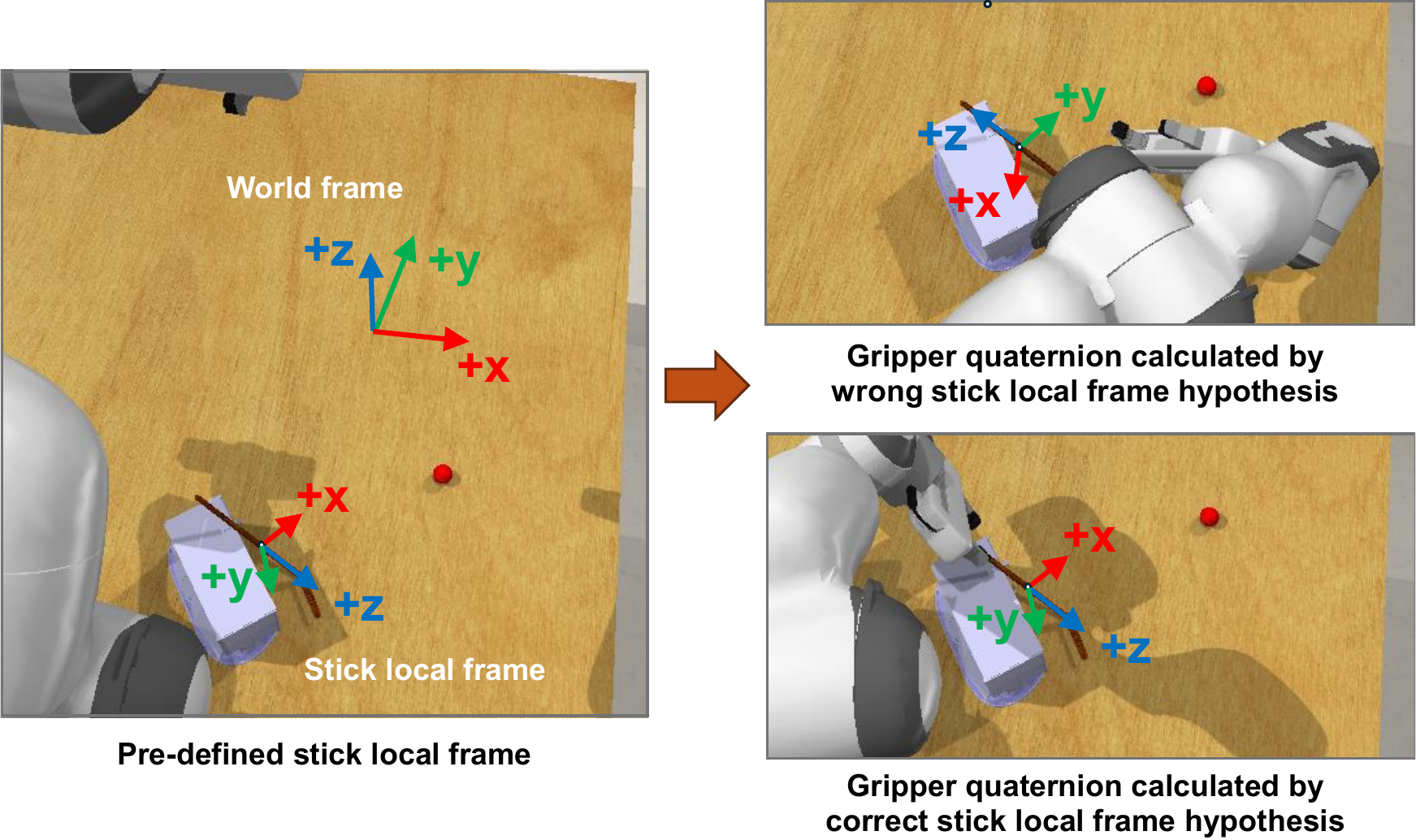}
  \caption{Local-frame ambiguity in hockey: an incorrect interpretation yields a failed grasp (upper right); a matching interpretation succeeds (lower right).}
  \label{fig:localframe}
\end{wrapfigure}

The robotic hockey task in Fig.~\ref{fig:localframe} illustrates how these choices interact. To grasp the stick and then strike the ball, the policy must locate the handle and head from the observed CoM position $p$ and orientation quaternion $q$. This requires both an interpretation of which local direction points toward each component and estimates of their distances from the CoM; neither is specified by the pose alone.

To act, the LLM must hypothesize a local direction $v_{\text{obj}} \in \mathbb{R}^3$ pointing toward the stick's head and identify task-relevant parameters. The direction is mapped to the world frame via $R(q)v_{\text{obj}}$, where $R(q)$ is the rotation matrix corresponding to $q$. The observed rotation and the hypothesized local alignment also determine the target gripper orientation. For grasping, the policy computes a target grasp position
\[
p_{\text{grasp}} = p - d_{\text{handle}} \cdot (R(q)v_{\text{obj}}),
\]
where $d_{\text{handle}}$ determines the precise
placement of the gripper along that direction. After grasping, the same abstraction yields the stick head position
\[
p_{\text{head}} = p + d_{\text{head}} \cdot (R(q)v_{\text{obj}}),
\]
which guides the striking motion toward the ball, where $d_{\text{head}}$ determines the relative distance from the CoM to the stick's head.

Errors in either component cause cascading failures. As shown in Fig.~\ref{fig:localframe}, misinterpreting the semantic direction (e.g., using $v_{\text{obj}}=[0,0,-1]^T$ instead of $v_{\text{obj}}=[0,0,1]^T$) inverts the geometry, leading to incorrect grasping and missed strikes. Similarly, inaccurate parameter estimates $d_{\text{handle}}$ and $d_{\text{head}}$ misalign execution even when the direction is correct.

Sparse observations often leave both task-relevant geometric relationships and the physical quantities needed for control unspecified. This motivates constructing a structured space of control programs around geometric hypotheses and associated parameterizations, then using execution feedback to search and refine that space.

\section{Problem Setup}
\label{Sec:PSB}

\subsection{Programmatic Control without Skill APIs}

We consider an embodied agent tasked with executing natural language instructions $\mathcal{I}$ in an unstructured environment. At each time step $t$, the agent receives an observation $o_t \in \mathcal{O}$ whose explicit object geometry is sparse. Depending on the observation interface, this may include object centers or full 6D poses, together with images, camera calibration, and robot state. A pose quaternion maps an object's local frame to the world frame, while an estimated center provides a positional reference even when the local orientation is unreliable. \tool{} uses the available information to formulate geometric hypotheses and construct policies. Task-relevant properties, such as functional directions, interaction locations, and articulation, remain only partially specified by these observations.

The action space $\mathcal{A}$ is continuous and operates at the low kinematic level, consisting of 6-DoF target end-effector poses and gripper states:
\[
a_t = [x, y, z, q_x, q_y, q_z, q_w, g] \in SE(3) \times [-1,1],
\]
where $(x,y,z)$ denotes the target end-effector position in the world frame, $(q_x,q_y,q_z,q_w)$ is the corresponding orientation quaternion, and $g \in [-1,1]$ is a normalized gripper opening/closing command.

To execute $a_t$, the robot's control stack converts the target pose into joint-level commands. For example, Cartesian-pose-to-joint inverse kinematics (IK) computes a target joint configuration, which a motion controller drives the robot toward. A gripper controller executes the opening or closing command $g$. The synthesized program uses updated observations to compute subsequent targets.

Our goal is to synthesize a programmatic policy $\Pi \in \mathcal{L}$ from a natural language instruction $\mathcal{I}$, where $\mathcal{L}$ denotes executable Python programs tailored for geometric reasoning and low-level control. Unlike API-driven Code-as-Policies~\citep{liang2023code}, which map instructions to high-level skill primitives (e.g., \texttt{grasp(obj)}), we operate in a \textit{skill-free} setting, where $\Pi$ acts as a direct, closed-loop controller that computes geometric transformations and target poses directly from observations. Once synthesized, the policy operates solely on observations:
\[
\Pi: \mathcal{O} \rightarrow \mathcal{A}.
\]

While programmatic policies offer interpretability and enable symbolic reasoning~\citep{verma2018programmatically}, zero-shot synthesis of such policies for low-level control is fundamentally challenged by the gap between sparse observations $\mathcal{O}$ and the latent geometric structure required for task execution.

\subsection{Latent Geometry and Environmental Ambiguity}

Effective control requires geometric information about how to interact with objects that is not fully specified by the observation interface. This includes functional directions, the placement of interaction parts, and articulation, together with the numerical quantities needed to compute executable motions. We categorize the resulting ambiguity into two types:
\begin{enumerate}[itemsep=6pt, topsep=4pt, parsep=0pt, leftmargin=*]
    \item \textbf{Geometric Semantic Ambiguity:} Ambiguity about task-relevant functional, spatial, or articulation relationships left unspecified by observations. Examples include which direction points toward a tool head, on which side of an object a handle or hinge lies, and how a door opens. Hypotheses express these relationships in coordinates supported by the available observations; interpreting object-local axes is one instance of this broader ambiguity.
    \item \textbf{Physical Parameter Ambiguity:} Unknown numerical quantities needed to instantiate control under a geometric hypothesis. These include distances from the CoM to a handle or tool head, grasp offsets, hinge displacements, sweep radii, and motion clearances. For example, a semantic hypothesis specifies the side on which a hinge lies and the opening motion, while its associated parameters specify the hinge offset and the extent of that motion.
\end{enumerate}

We organize candidate interpretations of this latent geometric structure and their associated parameters into a hypothesis space:
\[
\mathcal{H} = \mathcal{H}_{\text{sem}} \times \mathcal{H}_{\text{param}}.
\]
Under this formulation, low-level program synthesis becomes a joint search over the program $\Pi$ and a geometric hypothesis with associated parameters $h \in \mathcal{H}$.

\paragraph{Objective.} Formally, our objective is to select a program $\Pi^* \in \mathcal{L}$ and associated geometric hypothesis and parameters $h^* \in \mathcal{H}$ that maximize task success under sparse observations:
\begin{equation}
(\Pi^*, h^*) = \arg\max_{\Pi \in \mathcal{L},\, h \in \mathcal{H}} 
\;\; \mathbb{E}_{o_{1:T} \sim \mathcal{E}} 
\left[ \mathbf{1}\big( \Pi(\mathcal{I}, o_{1:T}; h) \models \mathcal{G} \big) \right],
\label{eq:objective}
\end{equation}
where $\mathcal{E}$ denotes the environment dynamics, $T$ is the maximum execution steps and $\mathbf{1}(\cdot)$ indicates satisfaction of the task goal $\mathcal{G}$ specified by the instruction $\mathcal{I}$.

\section{Method}
\label{Sec:Method}

\begin{figure}[t]
    \centering
    \includegraphics[width=1\textwidth]{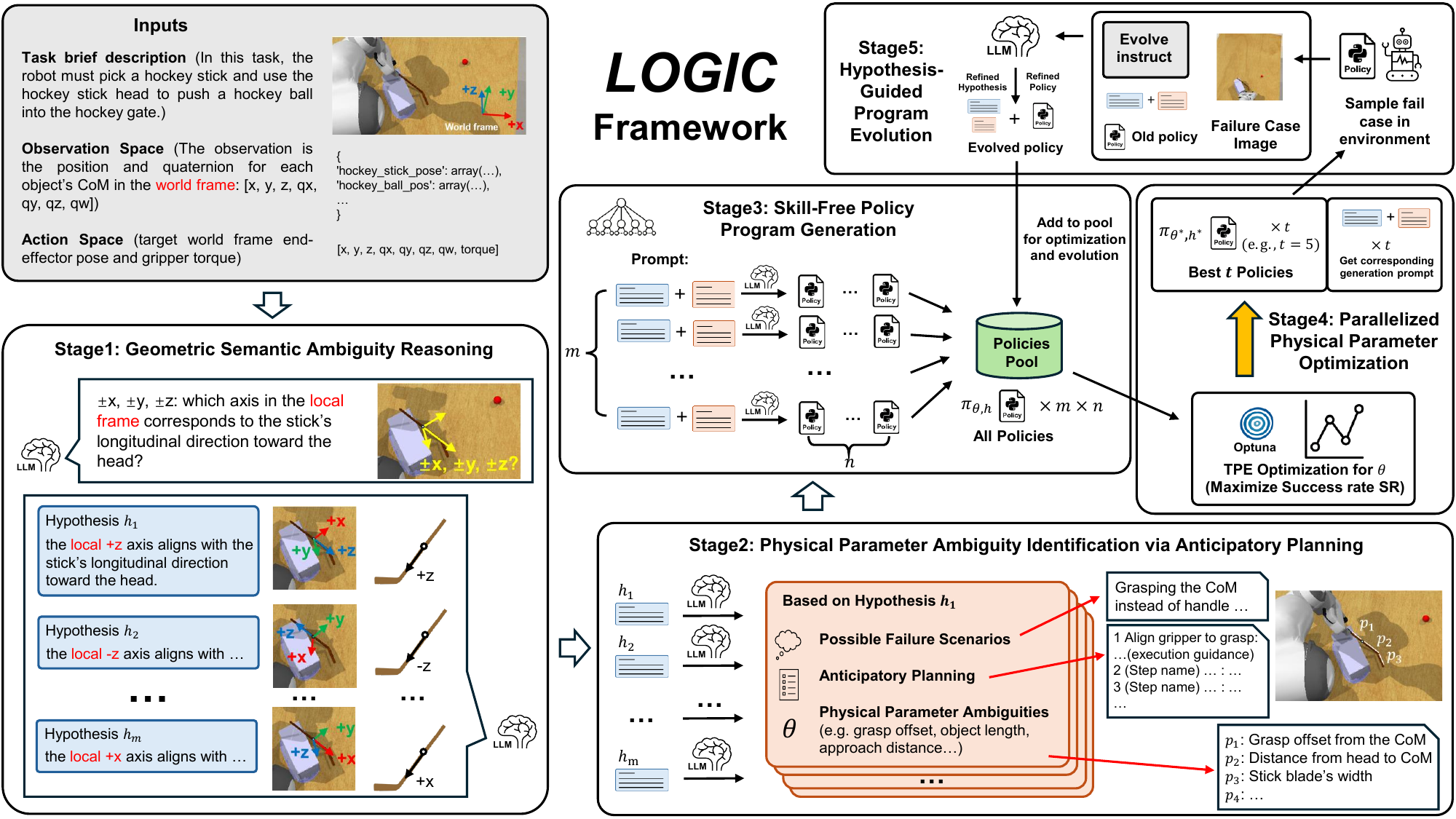}
    \caption{\tool{} constructs a program search space through geometric hypothesis branching and planning-based parameter identification, searches it through program generation and parameter optimization, and refines it using execution feedback.}
    \label{fig:method}
\end{figure}

We propose a framework that structures policy search around explicit geometric hypotheses. The LLM proposes alternative geometric interpretations and task-relevant parameterizations, which guide parallel program generation and optimization. Execution feedback ranks the resulting policies and guides their refinement. An overview of our framework is presented in Figure~\ref{fig:method}, and the complete pseudocode detailing the execution pipeline is provided in Algorithm~\ref{alg:pipline} within Appendix~\ref{sec:pipline algorithm}.

\subsection{Geometric Semantic Ambiguity Reasoning}
\label{subsec:branching}

\tool{} constructs hypotheses about the task-relevant geometry left unspecified by the observation interface before generating policies. These hypotheses describe functional directions, interaction locations, and articulation: for example, which direction points toward a tool head, where a handle lies relative to an object center, or how a door moves about its hinge. The LLM uses the task description and observation interface to determine which relationships require hypotheses and how to express them using the available geometric information.

Given the task description and observation interface, the LLM first identifies the geometric ambiguities relevant to execution (Appendix~\ref{subsec:prompt-identify}). Let $U = \{u_1, \dots, u_v\}$ denote these ambiguities. For each $u_i$, it proposes a finite set of plausible interpretations $V_i$ using its prior knowledge~\citep{huang2022language, ahn2022can} (Appendix~\ref{subsec:prompt-hypothesis}). We construct the hypothesis space as
\begin{equation}
    \mathcal{H}_{\text{sem}} = V_1 \times \dots \times V_v,
\end{equation}
where each $\alpha \in \mathcal{H}_{\text{sem}}$ combines assumptions about the task-relevant geometry. The resulting $m$ hypotheses define branches for subsequent planning, parameter identification, and policy generation (Sec.~\ref{subsec:policy_gen}).

Hypotheses are expressed in a frame supported by the observations. When reliable 6D object poses are available, the LLM can associate functional directions with local axes and use the observed quaternion to compute world-frame directions and gripper orientations. For example, a hockey-stick hypothesis may associate the head-facing direction with local $+x$, $-x$, or $+y$ (Fig.~\ref{fig:localframe}). When an oriented bounding box (OBB) provides a useful center estimate but an unreliable orientation, \tool{} uses the center as a positional reference and formulates hypotheses about hinge sides, handle-offset directions, and opening motions directly in the world frame (Appendix~\ref{subsec:perception-world-hypotheses}). In either case, the hypotheses guide the same planning, parameter optimization, and execution-based refinement procedure.

\subsection{Physical Parameter Ambiguity Identification via Anticipatory Planning}
\label{subsec:replanning}

Physical parameter ambiguity arises from task-critical quantities that are not specified by the observations, such as approach distances, grasp offsets, and clearance margins. Under each hypothesized geometric interpretation $\alpha \in \mathcal{H}_{\text{sem}}$, we prompt the LLM to refine the task description into an execution plan conditioned on $\alpha$ (Appendix~\ref{subsec:prompt-anticipatory}). Anticipating how each action could fail helps identify the quantities that must be exposed for optimization. The LLM produces a structured plan
\begin{equation}
    \mathcal{P}_\alpha = \big[ (s_1, e_1), (s_2, e_2), \dots, (s_k, e_k) \big],
\end{equation}
where each $s_i$ denotes a subtask (e.g., \textit{``Align gripper to grasp''}) and $e_i$ provides execution guidance under the given hypothesis. For example, if the stick's local $+z$ axis is hypothesized to point toward its head, $e_i$ may instruct the robot to align the gripper with that axis and approach at an offset along local $-z$ from the center of mass, toward the handle, to avoid premature contact with the head.

The explanations $e_i$ reference spatial quantities whose values must be chosen for successful execution. We therefore prompt the LLM to extract these quantities as explicit variables $\theta \in \mathbb{R}^d$, rather than committing to numerical values during planning. In the example, the displacement along local $-z$ becomes an \texttt{approach\_offset} parameter. The identified variables define the parameter space $\mathcal{H}_{\text{param}}$ associated with the hypothesis; different interpretations can require different quantities and parameterizations.

This process turns implicit numerical assumptions into optimization variables. The geometric hypothesis determines how the plan interprets the object, while anticipatory planning identifies which quantities the resulting program needs. Their numerical values are selected through execution in the subsequent optimization stage (Sec.~\ref{subsec:optimization}).

\subsection{Skill-Free Policy Program Generation}
\label{subsec:policy_gen}

For each geometric interpretation $\alpha \in \mathcal{H}_{\text{sem}}$ and its identified parameters, the LLM generates $n$ policy programs $\pi_{\theta,\alpha}$ guided by the anticipatory plan $\mathcal{P}_\alpha$ (Appendix~\ref{subsec:prompt-policy}). Each parameter is accompanied by an inferred range $[\text{min},\text{max}]$, defining its search bounds. These ranges reflect the LLM's estimates of feasible distances, clearances, and object scales; execution-based optimization then searches for effective values within them.

The generated programs obey a \textit{skill-free} constraint: they compute coordinate transformations, end-effector targets, and gripper commands directly from observations using the action interface in Section~\ref{Sec:PSB}. Consequently, the geometric interpretation must be implemented in the program's computations, rather than delegated to a predefined task-level skill API. The identified quantities appear as tunable parameters instead of fixed numerical choices embedded in the control logic.

Generation is independent across the $m$ hypothesis branches, so all $N=mn$ initial candidates can be generated in parallel before evaluation. Appendix~\ref{subsec:hockey_policy} illustrates the Hockey policy structure (Fig.~\ref{fig:example_policy}) and provides the complete example code.

\subsection{Parallelized Physical Parameter Optimization}
\label{subsec:optimization}

Having generated $m \times n$ parameterized policies $\{\pi_{\theta,\alpha}\}$ across the hypothesis space $\mathcal{H}$, we deploy them simultaneously in a parallelized black-box optimization pipeline. Each policy is anchored to a specific geometric interpretation $\alpha \in \mathcal{H}_{\text{sem}}$, while its associated task-relevant parameters $\theta \in \mathcal{H}_{\text{param}}$ are bounded within sensible reference ranges.

For each program with a fixed hypothesis $\alpha$, we optimize the corresponding parameters $\theta$ using the Tree-structured Parzen Estimator (TPE) algorithm implemented in Optuna~\citep{akiba2019optuna}. The objective is to maximize the expected success rate of the policy:
\[
    \theta^*(\alpha) = \argmax_{\theta \in \mathcal{H}_{\text{param}}} \mathbb{E}\left[S(\pi_{\theta,\alpha})\right].
\]
Across all hypotheses, this yields a set of optimized candidates $\{(\alpha, \theta^*(\alpha))\}$. The final solution is selected by evaluating their performance and choosing the best-performing pair:
\begin{equation}
    (\alpha^*, \theta^*) = \argmax_{\alpha \in \mathcal{H}_{\text{sem}}} \mathbb{E}\left[S(\pi_{\theta^*(\alpha),\alpha})\right].
\label{eq:selection}
\end{equation}

This parallel evaluation ranks policies generated under different geometric interpretations. A branch's score reflects the combined effect of its geometric hypothesis, generated program, and optimized parameters. We select the top $t$ policies across all branches by task success, retaining the combinations that provide the strongest starting points for refinement in Sec.~\ref{subsec:evolution}.

\subsection{Hypothesis-Guided Program Evolution}
\label{subsec:evolution}

Even after parameter optimization, candidates may exhibit failures caused by their geometric assumptions, parameterization, or control logic. We use execution-guided program evolution~\citep{novikov2025alphaevolve,liu2024evolution,hu2025multimodal} to refine the top $t$ candidates whose success rates satisfy $S(\pi)\geq\tau_{\text{min}}$. Each candidate retains its geometric hypothesis, anticipatory plan, and parameterization, providing an explicit context for diagnosing failures. Refinement therefore starts from hypothesis-conditioned programs that have already shown some task success.

For each selected candidate, we collect a failure trace and build a record containing the current policy code, success rate, and terminal observation image~\citep{hu2025multimodal,shinn2023reflexion}. The LLM receives this record together with the original generation prompt, which preserves the assumptions behind the candidate (Appendix~\ref{subsec:prompt-evolution}). It can revise geometric assumptions, modify control logic, introduce or adjust parameters, and refine their search bounds. These revisions reshape the space from which subsequent programs are generated and optimized; the search is not restricted to tuning the original parameter vector. Revised candidates undergo parameter optimization and selection again.

For example, failure feedback in Hockey leads to two changes (Fig.~\ref{fig:method}). \textit{Collision-aware trajectory generation} introduces a lateral offset that shifts the gripper sideways to avoid the stick's head, and a back offset that retracts the approach point along the handle. Together, these parameters define a multi-stage ``descend-and-slide'' trajectory with greater pre-grasp clearance. \textit{Feedback-driven execution} updates the stick's observed position after grasping to compensate for slippage and adds a goal-based stopping condition to prevent overshoot. The example illustrates how a failed execution can reveal missing parameters and motivate a different execution structure. Appendix~\ref{subsec:hockey_policy} provides the resulting policy illustration and full code.

\section{Experiments}
\label{Sec:Experiments}

\subsection{Experiment Setting}

\textbf{Environments.}
We evaluate our framework under two observation settings: simulator-provided object states and RGB-D perception. The first setting comprises 18 RLBench tasks~\citep{james2020rlbench} and three Robosuite tasks~\citep{zhu2020robosuite}. The perception setting emulates real-world conditions in which ground-truth object poses are unavailable: policies obtain geometric information through an RGB-D perception pipeline, without access to simulator-provided object poses. This evaluation comprises 20 tasks from RLBench, Robosuite, and LIBERO; the perception pipeline is described in Appendix~\ref{sec:perception-method}.

The 18 RLBench tasks are grouped into single-object manipulation, long-horizon sequential manipulation, and precise tool use and indirect manipulation. Table~\ref{tab:main_results} reports results for all 18 tasks; Appendix~\ref{subsec:rlbench} describes the categories.

\textbf{Baselines.}
For the RLBench and Robosuite evaluations with simulator-provided object states, we compare our approach against four state-of-the-art frameworks: \textbf{Code as Policies (CaP)}~\citep{liang2023code}, the foundational paradigm that directly maps language instructions to executable Python scripts for robotic control; \textbf{Evolution of Heuristics (EOH)}~\citep{liu2024evolution} and \textbf{AlphaEvolve}~\citep{novikov2025alphaevolve}, which are advanced evolutionary search methods that iteratively mutate and recombine code logic to discover optimal heuristic programs; and \textbf{MLES}~\citep{hu2025multimodal}, a recent evolutionary framework that incorporates multimodal visual feedback to guide the mutation of programmatic policies for control tasks. All baselines are strictly constrained to operate under the identical skill-free setting as our method, directly outputting low-level controller commands (6-DoF end-effector poses and gripper states) without the aid of predefined skill APIs. In their conventional implementations, ambiguous continuous variables (e.g., approach distances, grasp offsets, and clearance heights) are not explicitly parameterized. Instead, the LLM hardcodes these values as numerical constants within the generated policy body \citep{liang2023code, bosio2025combining}. To ensure a fair comparison, we apply a post-generation regularization step to all baselines. We use regular expressions to extract hardcoded numerical constants from the generated programs, lift them into tunable parameters (e.g., \texttt{param0}, \texttt{param1}), and optimize them using the same parallel black-box routine (Optuna TPE) as in our method.

For the perception setting, we compare with CaP and CaP-Agent0, the reference agent provided by CaP-X~\citep{fu2026capx}, using the same perception tools and control interface. CaP receives TPE optimization of its numerical parameters, whereas CaP-Agent0 revises code through execution feedback within each episode. We also evaluate two stronger variants of CaP-Agent0 that use a similar number of environment steps as \tool{}, and two vision-language-action (VLA) policies: OpenVLA~\citep{kim2024openvla} and $\pi_{0.5}$~\citep{intelligence2025pi05}. The evaluation procedures are detailed in Appendix~\ref{subsec:perception-pipeline}.

\textbf{Implementation Details.}
For code generation and reflective reasoning in the comparisons using simulator-provided object states, we utilize the \texttt{gpt-5-mini} model across both our framework and the four baselines. For parameter optimization, we employ the Tree-structured Parzen Estimator (TPE) algorithm provided by the Optuna framework~\citep{akiba2019optuna}, which explores the continuous parameter landscape over multiple episodic rollouts. The number of trials used in TPE, as well as the evaluator settings and other hyperparameters, can be found in Appendix~\ref{Sec:hyperparameters}.

\textbf{Evaluation Metrics.}
Our primary metric is the final Success Rate (SR). For the RLBench and Robosuite experiments with simulator-provided object states, we conduct evaluations across 5 independent random seeds, computing the SR over 50 randomized held-out environment initializations per seed. Mean SR and standard deviation across seeds are reported in Table~\ref{tab:main_results} for all 18 RLBench tasks and Appendix~\ref{subsec:robosuite} for Robosuite. All tuning and selection use a disjoint optimization set, and the final program is frozen before held-out evaluation (Appendix~\ref{subsec:heldout}). The perception evaluation uses 50 held-out episodes per task, as described in Appendix~\ref{subsec:perception-pipeline}.

\subsection{Results with Simulator-Provided States}

Table~\ref{tab:main_results} reports results for all 18 RLBench tasks. Our method consistently outperforms all competitors across all three categories. Even without the final visual-feedback evolution stage, \tool{} (w/o Evol.) reaches an average success rate of 65\%, substantially exceeding every fully evolved baseline. This indicates that much of the advantage is already present in geometric hypothesis branching and parameterized policy generation and optimization. Evolution further improves the average success rate to 71\%. The evolutionary methods AlphaEvolve and EOH yield only modest gains over CaP through code mutation, failing to address the "curse of dimensionality" inherent in low-level 6-DoF control; MLES, despite using visual feedback similar to our final stage, performs worse than both, since sparse failure signals produce unstable or misleading updates that drift toward suboptimal solutions. These results support geometry-conditioned policy search as an effective way to generate candidates for subsequent refinement.

\begin{table}[H]
\small
\setlength{\tabcolsep}{3pt}
\caption{RLBench success rates (mean $\pm$ std) on all 18 tasks over 5 seeds, with 50 held-out episodes per seed. The Average row averages task means.}
\label{tab:main_results}
\vspace{5pt}
\centering
\adjustbox{max width=0.99\textwidth}{
\begin{tabular}{l|cc|cccc}
    \toprule
    \textbf{Task Name} & \shortstack{\textbf{\tool} \\ \textbf{(Full)}} & \shortstack{\textbf{\tool} \\ \textbf{(w/o Evol.)}} & \textbf{CaP} & \textbf{AlphaEvolve} & \textbf{EOH} & \textbf{MLES} \\
    \midrule
    \multicolumn{7}{l}{\textbf{Task Type: Single Object Manipulation}} \\
    \midrule
    OpenBox & $\mathbf{0.72} \pm 0.21$ & $0.66 \pm 0.20$ & $0.47 \pm 0.14$ & $0.48 \pm 0.19$ & $0.50 \pm 0.24$ & $0.21 \pm 0.11$ \\
    OpenDrawer & $\mathbf{0.90} \pm 0.03$ & $0.88 \pm 0.04$ & $0.24 \pm 0.21$ & $0.18 \pm 0.19$ & $0.46 \pm 0.13$ & $0.39 \pm 0.11$ \\
    OpenOven & $\mathbf{0.58} \pm 0.16$ & $0.53 \pm 0.14$ & $0.14 \pm 0.08$ & $0.39 \pm 0.17$ & $0.23 \pm 0.10$ & $0.20 \pm 0.10$ \\
    OpenWashingMachine & $\mathbf{0.48} \pm 0.13$ & $0.46 \pm 0.12$ & $0.27 \pm 0.14$ & $0.26 \pm 0.05$ & $0.21 \pm 0.08$ & $0.23 \pm 0.15$ \\
    SlideCabinetOpen & $\mathbf{0.64} \pm 0.12$ & $0.59 \pm 0.14$ & $0.27 \pm 0.18$ & $0.34 \pm 0.22$ & $0.31 \pm 0.26$ & $0.31 \pm 0.19$ \\
    TakeMoneyOutSafe & $\mathbf{0.67} \pm 0.35$ & $0.62 \pm 0.34$ & $0.08 \pm 0.09$ & $0.18 \pm 0.12$ & $0.07 \pm 0.06$ & $0.07 \pm 0.05$ \\
    TakeToiletRollOffStand & $\mathbf{0.94} \pm 0.03$ & $0.90 \pm 0.08$ & $0.72 \pm 0.17$ & $0.82 \pm 0.08$ & $0.76 \pm 0.18$ & $0.78 \pm 0.08$ \\
    TakeFrameOffHanger & $\mathbf{0.90} \pm 0.03$ & $0.85 \pm 0.05$ & $0.74 \pm 0.13$ & $0.78 \pm 0.08$ & $0.83 \pm 0.05$ & $0.75 \pm 0.05$ \\
    \midrule
    \multicolumn{7}{l}{\textbf{Task Type: Long-Horizon Sequential Manipulation}} \\
    \midrule
    BlockPyramid & $\mathbf{0.74} \pm 0.06$ & $0.62 \pm 0.12$ & $0.17 \pm 0.08$ & $0.15 \pm 0.09$ & $0.08 \pm 0.03$ & $0.18 \pm 0.06$ \\
    PutItemInDrawer & $\mathbf{0.65} \pm 0.23$ & $0.57 \pm 0.29$ & $0.02 \pm 0.03$ & $0.18 \pm 0.13$ & $0.12 \pm 0.15$ & $0.07 \pm 0.09$ \\
    PutShoesInBox & $\mathbf{0.71} \pm 0.18$ & $0.61 \pm 0.14$ & $0.08 \pm 0.05$ & $0.14 \pm 0.12$ & $0.07 \pm 0.08$ & $0.13 \pm 0.09$ \\
    PutMoneyInSafe & $\mathbf{0.74} \pm 0.13$ & $0.71 \pm 0.09$ & $0.17 \pm 0.05$ & $0.28 \pm 0.12$ & $0.17 \pm 0.14$ & $0.33 \pm 0.20$ \\
    StackCups & $\mathbf{0.81} \pm 0.10$ & $0.70 \pm 0.14$ & $0.45 \pm 0.17$ & $0.68 \pm 0.10$ & $0.56 \pm 0.16$ & $0.52 \pm 0.07$ \\
    TakeCupOutFromCabinet & $\mathbf{0.60} \pm 0.12$ & $0.58 \pm 0.11$ & $0.23 \pm 0.11$ & $0.24 \pm 0.13$ & $0.33 \pm 0.16$ & $0.41 \pm 0.14$ \\
    \midrule
    \multicolumn{7}{l}{\textbf{Task Type: Precise Tool Use \& Indirect Manipulation}} \\
    \midrule
    HitBallWithQueue & $\mathbf{0.82} \pm 0.16$ & $0.77 \pm 0.17$ & $0.03 \pm 0.04$ & $0.14 \pm 0.11$ & $0.06 \pm 0.06$ & $0.06 \pm 0.07$ \\
    Hockey & $\mathbf{0.76} \pm 0.19$ & $0.62 \pm 0.23$ & $0.28 \pm 0.15$ & $0.24 \pm 0.08$ & $0.20 \pm 0.02$ & $0.24 \pm 0.13$ \\
    PutUmbrellaInUmbrellaStand & $\mathbf{0.38} \pm 0.12$ & $0.36 \pm 0.14$ & $0.26 \pm 0.08$ & $0.20 \pm 0.13$ & $0.12 \pm 0.07$ & $0.12 \pm 0.07$ \\
    ScoopWithSpatula & $\mathbf{0.83} \pm 0.09$ & $0.73 \pm 0.10$ & $0.28 \pm 0.10$ & $0.43 \pm 0.14$ & $0.46 \pm 0.20$ & $0.41 \pm 0.14$ \\
    \midrule
    \textbf{Average (all 18 tasks)} & \textbf{0.71} & 0.65 & 0.27 & 0.34 & 0.31 & 0.30 \\
    \bottomrule
\end{tabular}
}
\end{table}

Appendix~\ref{subsec: sample-efficiency} analyzes sample and computational efficiency. Appendix~\ref{sec:additional-experiments} details the held-out protocol, the VLM-as-judge control, and per-task compute budgets; Appendix~\ref{subsec:noise} reports robustness to pose noise.

\paragraph{Robosuite.} We also evaluate \tool{} and the same four baselines on Robosuite, another manipulation benchmark, with its continuous Operational Space Controller. \tool{} again achieves the highest mean success rate on all three tasks. Appendix~\ref{subsec:robosuite} reports the detailed results.

\paragraph{Search budget.} All baselines in Table~\ref{tab:main_results} receive the same number of generated programs and environment rollouts as \tool{} (Full). \tool{} (w/o Evol.) uses less than half of this budget and already outperforms every baseline, and the full pipeline takes much less wall-clock time than the evolutionary baselines. Appendix~\ref{subsec:compute} reports the budgets of all methods.

\subsection{Results under RGB-D Perception}

Under the perception setting, policies rely on geometric information estimated from RGB-D observations rather than ground-truth object poses, emulating the observation constraints of real-world deployment. We evaluate 7 RLBench, 2 Robosuite, and 11 LIBERO tasks using the perception and control interface adopted from CaP-X~\citep{fu2026capx}. SAM3 segmentation, depth back-projection, and oriented bounding-box fitting provide an estimated object center. \tool{} expresses hypotheses about interaction locations, hinges, and opening motions directly in the world frame in such environments. In our experience, the absence of reliable object orientation limits fine-grained tool alignment. Appendix~\ref{sec:perception-method} discusses this limitation, describes the perception pipeline, and illustrates how failure feedback can revise an opening-motion hypothesis.

\tool{}, CaP, and CaP-Agent0 receive the same task descriptions, API documentation, and perception tools. Both \tool{} and CaP optimize policy parameters with TPE and select a policy using optimization-set success before held-out evaluation. CaP-Agent0 instead generates and executes code within each episode, using execution and visual feedback for at most ten feedback rounds. Since \tool{} interacts with the environment more than the original CaP-Agent0, the two stronger variants bring CaP-Agent0 to a similar number of environment steps: one raises the limit of feedback rounds from 10 to 100, and the other keeps 10 rounds and applies TPE to the numerical parameters of the resulting policy. The VLA policies are run from their LIBERO checkpoints without additional training. Table~\ref{tab:perception-budget} reports the LLM and environment-interaction budgets of these search procedures.

\begin{table}[htbp]
\small
\setlength{\tabcolsep}{3pt}
\caption{Success rates on all 20 tasks under RGB-D perception, measured on 50 held-out episodes per task. The final row averages task means. All methods (excluding the VLA policies) share the perception tools and control interface.}
\label{tab:perception-main}
\vspace{5pt}
\centering
\adjustbox{max width=0.99\textwidth}{
\begin{tabular}{l|cc|ccc|cc}
    \toprule
    & & & \multicolumn{3}{c|}{\textbf{CaP-Agent0}} & \multicolumn{2}{c}{\textbf{VLA}} \\
    \cmidrule(lr){4-6} \cmidrule(lr){7-8}
    \textbf{Task} & \textbf{\tool{}} & \textbf{CaP} & \textbf{10 rounds} & \textbf{100 rounds} & \textbf{10 rounds + TPE} & \textbf{OpenVLA} & $\bm{\pi_{0.5}}$ \\
    \midrule
    \multicolumn{8}{l}{\textbf{RLBench}} \\
    \midrule
    open the microwave & $\mathbf{0.86} \pm 0.03$ & $0.00 \pm 0.00$ & $0.04 \pm 0.04$ & $0.53 \pm 0.20$ & $0.60 \pm 0.03$ & $0.00 \pm 0.00$ & $0.04 \pm 0.06$ \\
    open the drawer & $\mathbf{0.85} \pm 0.05$ & $0.67 \pm 0.06$ & $0.14 \pm 0.02$ & $0.71 \pm 0.07$ & $0.42 \pm 0.06$ & $0.00 \pm 0.00$ & $0.00 \pm 0.00$ \\
    slide the cabinet door open & $\mathbf{0.55} \pm 0.18$ & $0.45 \pm 0.08$ & $0.22 \pm 0.08$ & $0.40 \pm 0.03$ & $0.43 \pm 0.10$ & $0.04 \pm 0.06$ & $0.00 \pm 0.00$ \\
    close the fridge & $0.86 \pm 0.07$ & $0.86 \pm 0.04$ & $0.73 \pm 0.02$ & $\mathbf{0.89} \pm 0.02$ & $0.83 \pm 0.06$ & $0.10 \pm 0.14$ & $0.34 \pm 0.14$ \\
    push the button & $\mathbf{0.98} \pm 0.02$ & $0.02 \pm 0.03$ & $0.87 \pm 0.02$ & $0.92 \pm 0.02$ & $0.94 \pm 0.06$ & $0.07 \pm 0.10$ & $0.51 \pm 0.11$ \\
    close the drawer & $0.84 \pm 0.06$ & $\mathbf{1.00} \pm 0.00$ & $0.86 \pm 0.03$ & $0.92 \pm 0.03$ & $0.89 \pm 0.04$ & $0.00 \pm 0.00$ & $0.23 \pm 0.32$ \\
    close the laptop lid & $0.56 \pm 0.02$ & $0.56 \pm 0.09$ & $0.73 \pm 0.09$ & $\mathbf{0.84} \pm 0.11$ & $0.75 \pm 0.10$ & $0.08 \pm 0.11$ & $0.04 \pm 0.06$ \\
    \midrule
    \multicolumn{8}{l}{\textbf{Robosuite}} \\
    \midrule
    stack the cube & $\mathbf{1.00} \pm 0.00$ & $0.97 \pm 0.01$ & $0.90 \pm 0.02$ & $0.97 \pm 0.02$ & $\mathbf{1.00} \pm 0.00$ & $0.00 \pm 0.00$ & $0.00 \pm 0.00$ \\
    lift the cube & $\mathbf{0.99} \pm 0.01$ & $0.98 \pm 0.01$ & $0.78 \pm 0.03$ & $0.79 \pm 0.04$ & $0.83 \pm 0.11$ & $0.00 \pm 0.00$ & $0.00 \pm 0.00$ \\
    \midrule
    \multicolumn{8}{l}{\textbf{LIBERO}} \\
    \midrule
    turn on the stove & $0.93 \pm 0.01$ & $0.58 \pm 0.05$ & $0.11 \pm 0.06$ & $0.48 \pm 0.10$ & $0.72 \pm 0.15$ & $0.92 \pm 0.03$ & $\mathbf{1.00} \pm 0.00$ \\
    open the top drawer of the cabinet & $\mathbf{0.98} \pm 0.02$ & $0.02 \pm 0.02$ & $0.03 \pm 0.02$ & $0.04 \pm 0.04$ & $0.25 \pm 0.03$ & $0.00 \pm 0.00$ & $0.00 \pm 0.00$ \\
    turn off the stove & $\mathbf{0.45} \pm 0.01$ & $0.25 \pm 0.02$ & $0.17 \pm 0.05$ & $0.24 \pm 0.20$ & $0.27 \pm 0.09$ & $0.00 \pm 0.00$ & $0.00 \pm 0.00$ \\
    put the bowl on top of the cabinet & $\mathbf{1.00} \pm 0.00$ & $0.00 \pm 0.00$ & $0.95 \pm 0.02$ & $\mathbf{1.00} \pm 0.00$ & $0.96 \pm 0.06$ & $\mathbf{1.00} \pm 0.00$ & $0.98 \pm 0.03$ \\
    put the bowl on the plate & $0.95 \pm 0.03$ & $\mathbf{1.00} \pm 0.00$ & $0.30 \pm 0.15$ & $0.49 \pm 0.14$ & $0.38 \pm 0.05$ & $0.87 \pm 0.06$ & $\mathbf{1.00} \pm 0.00$ \\
    put the tomato sauce in the basket & $\mathbf{1.00} \pm 0.00$ & $0.95 \pm 0.01$ & $0.43 \pm 0.04$ & $0.82 \pm 0.05$ & $0.96 \pm 0.02$ & $0.56 \pm 0.14$ & $0.98 \pm 0.02$ \\
    put the orange juice in the basket & $\mathbf{1.00} \pm 0.00$ & $0.95 \pm 0.02$ & $0.51 \pm 0.19$ & $0.70 \pm 0.19$ & $0.72 \pm 0.04$ & $0.94 \pm 0.03$ & $0.96 \pm 0.02$ \\
    put the wine bottle on top of the cabinet & $\mathbf{1.00} \pm 0.00$ & $0.98 \pm 0.00$ & $0.19 \pm 0.19$ & $0.50 \pm 0.24$ & $0.91 \pm 0.10$ & $0.80 \pm 0.16$ & $0.94 \pm 0.05$ \\
    put the red mug on the plate & $\mathbf{0.92} \pm 0.02$ & $0.88 \pm 0.04$ & $0.35 \pm 0.01$ & $0.42 \pm 0.24$ & $0.68 \pm 0.08$ & $0.00 \pm 0.00$ & $0.46 \pm 0.11$ \\
    open the microwave & $\mathbf{0.97} \pm 0.01$ & $0.00 \pm 0.00$ & $0.02 \pm 0.02$ & $0.26 \pm 0.14$ & $0.46 \pm 0.24$ & $0.00 \pm 0.00$ & $0.00 \pm 0.00$ \\
    put the frying pan on the stove & $\mathbf{0.54} \pm 0.20$ & $0.51 \pm 0.06$ & $0.48 \pm 0.06$ & $0.52 \pm 0.12$ & $0.51 \pm 0.07$ & $0.00 \pm 0.00$ & $0.00 \pm 0.00$ \\
    \midrule
    \textbf{Average (all 20 tasks)} & $\mathbf{0.86}$ & $0.58$ & $0.44$ & $0.62$ & $0.68$ & $0.27$ & $0.37$ \\
    \bottomrule
\end{tabular}
}
\end{table}

Table~\ref{tab:perception-main} presents all 20 tasks, spanning the three benchmarks and several interaction types. \tool{} achieves the highest mean success rate across the 20-task evaluation. Its gains on microwave and drawer opening are consistent with the need to infer contact locations and articulation that an estimated center does not specify. The two stronger variants raise the average success rate of CaP-Agent0 from 0.44 to 0.62 with 100 feedback rounds and to 0.68 with TPE, while \tool{} remains the best on average and uses far fewer LLM requests. The VLA policies perform well on LIBERO pick-and-place tasks close to their fine-tuning demonstrations but rarely succeed on articulated objects or on the RLBench and Robosuite tasks. These results support the effectiveness of searching over interaction hypotheses and their associated control parameters under incomplete perceptual observations. Appendix~\ref{subsec:perception-pipeline} describes the baselines and compares their budgets.

\Needspace{8\baselineskip}
\subsection{Ablation Studies}
\begingroup
\setlength{\intextsep}{2pt plus 2pt minus 1pt}

\paragraph{Ablation.} We evaluate the contribution of each component by removing key stages of the pipeline on nine tasks (Table~\ref{tab:ablation}). \textit{w/o Geometric Branching} removes explicit geometric reasoning and repeatedly samples policies under the same search budget, while keeping parameter identification and evolution. \textit{w/o Physical Params Identification} retains geometric hypothesis branching but omits explicit identification of ambiguous physical quantities. Instead, it uses regular expressions to extract hardcoded numerical constants from LLM-sampled programs and optimizes their values.
\textit{w/o Evolution} removes the visual-feedback refinement. Removing either geometric semantic reasoning or physical parameter ambiguity identification substantially degrades performance, lowering the average success rate from 0.82 to 0.46 and 0.66, supporting the contribution of both components to effective policy synthesis. Removing evolution lowers the average to 0.75. Appendix~\ref{subsec:ablationstudies} gives further details, and Appendix~\ref{subsec:ImpactofModel} studies how the framework scales across different LLM backbones.

\begin{table}[H]
\vspace{8pt}
\footnotesize
\caption{Ablation results on nine tasks. The last three tasks use RGB-D perception.}
\label{tab:ablation}
\vspace{1pt}
\centering
\adjustbox{max width=0.99\textwidth}{
\begin{tabular}{l|c|ccc}
    \toprule
    \textbf{Task} & \textbf{\tool{} (Full)} & \shortstack{\textbf{\textit{w/o}}\\\textbf{Evolution}} & \shortstack{\textbf{\textit{w/o} Physical}\\\textbf{Params Identification}} & \shortstack{\textbf{\textit{w/o} Geometric}\\\textbf{Branching}} \\
    \midrule
    OpenDrawer        & $\mathbf{0.90} \pm 0.03$ & $0.88 \pm 0.04$ & $0.77 \pm 0.07$ & $0.53 \pm 0.02$ \\
    BlockPyramid      & $\mathbf{0.74} \pm 0.06$ & $0.62 \pm 0.12$ & $0.51 \pm 0.02$ & $0.33 \pm 0.06$ \\
    Hockey            & $\mathbf{0.76} \pm 0.19$ & $0.62 \pm 0.23$ & $0.25 \pm 0.12$ & $0.36 \pm 0.07$ \\
    TakeMoneyOutSafe  & $\mathbf{0.67} \pm 0.35$ & $0.62 \pm 0.34$ & $0.64 \pm 0.09$ & $0.23 \pm 0.33$ \\
    PutItemInDrawer   & $\mathbf{0.65} \pm 0.23$ & $0.57 \pm 0.29$ & $0.45 \pm 0.21$ & $0.20 \pm 0.06$ \\
    ScoopWithSpatula  & $\mathbf{0.83} \pm 0.09$ & $0.73 \pm 0.10$ & $0.70 \pm 0.20$ & $0.46 \pm 0.13$ \\
    \midrule
    open the microwave (RLBench)  & $\mathbf{0.86} \pm 0.03$ & $0.82 \pm 0.06$ & $0.81 \pm 0.03$ & $0.57 \pm 0.15$ \\
    stack the cube (Robosuite)    & $\mathbf{1.00} \pm 0.00$ & $\mathbf{1.00} \pm 0.00$ & $\mathbf{1.00} \pm 0.00$ & $0.98 \pm 0.02$ \\
    turn on the stove (LIBERO)    & $\mathbf{0.93} \pm 0.01$ & $0.89 \pm 0.12$ & $0.82 \pm 0.08$ & $0.44 \pm 0.24$ \\
    \midrule
    \textbf{Average (9 tasks)} & $\mathbf{0.82}$ & $0.75$ & $0.66$ & $0.46$ \\
    \bottomrule
\end{tabular}
}
\vspace{-5pt}
\end{table}

\paragraph{Baselines with parameter identification.} We further equip each baseline with the same physical parameter ambiguity identification as \tool{} and let it generate diverse programs under the same budget, but without geometric branching. Experiments show that \tool{} still outperforms all of these baselines, indicating that parameter identification alone does not account for its improvement. Table~\ref{tab:explicit-params} in Appendix~\ref{subsec:explicit-params} reports the detailed results.

\endgroup

\FloatBarrier

\section{Related Work and Conclusion}

\textbf{Code-as-Policies and Programmatic Control.}
Code-as-policies methods synthesize executable robot controllers~\citep{liang2023code, singh2022progprompt}, with extensions to situated program generation~\citep{singh2022progprompt}, task-to-code mapping~\citep{wang2023demo2code}, and reward generation for reinforcement learning~\citep{ma2023eureka, yu2023language}. \citet{ahn2025towards} use neuro-symbolic verification to improve the reliability of generated code. These approaches typically compose predefined primitives or specify rewards for learned policies. Our focus is on synthesizing the geometric computations and control parameters needed to produce end-effector targets without task-level skill APIs.

Appendix~\ref{Sec:RelatedWork} expands the related work in a broader context.

\textbf{Conclusion.}
\tool{} constructs, searches, and refines a space of control programs organized by geometric hypotheses and task-relevant parameters. Evaluations across RLBench, Robosuite, and LIBERO support this formulation for policy synthesis from sparse object states and RGB-D-derived geometry, producing reusable controllers without task-level skill APIs.

\section{Limitations}
\label{sec:main-limitations}

Our evaluation is limited to the manipulation of rigid objects in simulation, and transfer to physical robots remains untested. In addition, unreliable object orientation estimates limit performance on tasks requiring precise tool alignment. Further limitations are discussed in Appendix~\ref{sec:limitation}.

\section*{Reproducibility Statement} 

Our code is available at \url{https://github.com/RU-Automated-Reasoning-Group/Logic}. Detailed hyperparameter settings are provided in Appendix~\ref{Sec:hyperparameters}.

\section*{AI Use Statement}
Large language models are a component of the proposed method, as described in Section~\ref{Sec:Method}. 
AI tools were utilized in the drafting of this manuscript strictly to improve language fluency, word choice, and overall logical flow. The authors maintain complete oversight and responsibility for the final scientific content.

\bibliography{Reference/Reference}
\bibliographystyle{iclr2027_conference}

\newpage 
\appendix

\section{Related Work}
\label{Sec:RelatedWork}

\textbf{Large Language Models for Robotic Planning.}
The emergence of Large Language Models (LLMs) has revolutionized high-level robotic task planning by enabling agents to reason over complex, natural language instructions~\citep{brown2020language, tellex2020robots}. Early efforts like SayCan~\citep{ahn2022can} and Inner Monologue~\citep{huang2022inner} leveraged LLMs to decompose long-horizon tasks into sequences of pre-defined skills, grounding language in robotic affordances. Subsequent work has expanded this paradigm to include multimodal reasoning~\citep{zeng2022socratic}, hierarchical planning~\citep{huang2022language}, and self-correction through natural language feedback~\citep{sharma2022correcting}. While these methods excel at semantic reasoning, they often rely on fixed skill libraries, which limits their ability to adapt to tasks that require precise, low-level coordination. Our work builds upon these planning capabilities but extends them to direct low-level control, bypassing the need for pre-existing skill primitives.

\textbf{Code-as-Policies and Programmatic Control.}
The "code-as-policies" paradigm, where LLMs generate executable programs to control robots, has gained significant traction~\citep{liang2023code, singh2022progprompt}. Models like Code as Policies (CaP) use LLMs to write Python scripts that orchestrate robotic behaviors by calling API functions. This approach also been extended to include situated program generation~\citep{singh2022progprompt}, task-to-code mapping~\citep{wang2023demo2code}, and automated reward engineering for reinforcement learning, as demonstrated by Eureka~\citep{ma2023eureka, yu2023language}. To mitigate the limited environmental grounding and lack of robustness in dynamic or partially observable settings, \citet{ahn2025towards} introduced a neuro-symbolic framework that employs symbolic verification to ensure the reliability of LLM-generated code. However, these frameworks typically assume a "thick" API layer or provide rewards for training black-box neural policies. In contrast, programmatic policies in our work are "skill-free", requiring the LLM to perform direct geometric and physical reasoning to output low-level 6-DoF poses~\citep{verma2018programmatically}.

\textbf{LLM-Guided Evolutionary Search and Discovery.}
Automated discovery of algorithms through LLM-guided evolution has emerged as a powerful technique for scientific and mathematical discovery~\citep{romera2024mathematical, novikov2025alphaevolve}. Systems like FunSearch~\citep{romera2024mathematical} use an iterative process to discover mathematical witnesses, while AlphaEvolve~\citep{novikov2025alphaevolve} and Evolution of Heuristics (EOH)~\citep{liu2024evolution} automate the discovery of optimization heuristics. In the robotics domain, MLES~\citep{hu2025multimodal} has explored evolving programmatic policies. Our work advances this line of research by introducing a systematic ambiguity resolution mechanism, which prevents the evolutionary search from being derailed by ambiguous environmental information—a common failure mode in prior methods~\citep{lehman2023evolution, hemberg2024evolving}.

\textbf{Reinforcement Learning for Dexterous Manipulation.}
Deep reinforcement learning remains the dominant approach for training policies in high-dimensional, continuous action spaces~\citep{sutton1998reinforcement, schulman2017proximal}. RL has achieved human-level performance in dexterous in-hand manipulation~\citep{andrychowicz2020learning, handa2023dextreme} and vision-based control~\citep{kalashnikov2018scalable, florence2022implicit}. However, RL's reliance on extensive reward shaping~\citep{hadfield2017inverse, booth2023perils} and its "black-box" nature pose challenges for transparency and safety. Our framework aims to achieve the performance levels of RL without dense reward shaping while maintaining the interpretability of programmatic policies. By using LLMs to perform structured search over environmental hypotheses, we bridge the gap between high-level reasoning and low-level dexterity~\citep{james2020rlbench}.

\subsection{Relation to Learning-Based and VLM-Centric Approaches}
\label{subsec:positioning}

\begin{table}[h]
\small
\caption{Conceptual comparison of \tool{} with representative learning-based and VLM-centric approaches to robotic manipulation.}
\label{tab:conceptual}
\vspace{5pt}
\centering
\adjustbox{max width=0.99\textwidth}{
\begin{tabular}{l|llll}
    \toprule
    \textbf{Method} & \textbf{Observation} & \textbf{Robot data} & \textbf{Task-level skills} & \textbf{Policy representation} \\
    \midrule
    \textbf{\tool{} (ours)} & object centers/poses & execution rollouts & none & control program \\
    End-to-end VLA (OpenVLA, $\pi_0$) & raw images & demonstrations & none & neural policy \\
    Hierarchical (Hi Robot) & raw images & demonstrations & learned low-level policy & language subgoals + VLA \\
    ReKep & RGB-D & no task-specific data & none & keypoint constraints \\
    Code-as-Policies & perception APIs & no task-specific training & interface-dependent & control program \\
    \bottomrule
\end{tabular}
}
\end{table}

VLA models such as RT-2~\citep{brohan2023rt2}, OpenVLA~\citep{kim2024openvla}, and $\pi_0$~\citep{black2024pi0} learn mappings from images and language to actions using robot demonstrations. Hi Robot~\citep{shi2025hirobot} adds a high-level VLM that interprets instructions and feedback, issuing language subgoals to a learned low-level VLA. Modular approaches expose other useful intermediate representations: ReKep~\citep{huang2024rekep} optimizes motions subject to visually grounded keypoint constraints, and Code-as-Monitor~\citep{zhou2024codeasmonitor} generates constraints for execution monitoring. Recent evaluations of GPT-6 Astra also demonstrate agents that repeatedly interpret camera observations and issue end-effector commands~\citep{menon2026astra}. These approaches illustrate different allocations of reasoning, perception, and control. Table~\ref{tab:conceptual} summarizes representative interfaces and policy representations; its robot-data column concerns robot training or task-specific synthesis, and all methods may rely on pretrained foundation models.

\tool{} produces a reusable control program through execution-guided synthesis, without task-specific demonstrations or a pretrained motor policy. Its distinctive mechanism is the construction and refinement of a search space organized by geometric hypotheses and their associated parameters. The program computes 6-DoF end-effector targets and gripper commands from available observations, and a standard controller realizes them. This representation exposes assumptions, branches, and parameters for inspection and testing, and avoids repeated LLM calls for action generation once synthesis is complete. Learned perception can remain part of the observation interface. Relative to ReKep, \tool{} explores geometric assumptions through policy rollouts, using sparse object centers or poses instead of requiring detected relational keypoints. Its synthesis therefore requires an executable environment for repeated evaluation. Our experiments compare code-generation and program-search methods under shared interfaces and evaluate the released LIBERO checkpoints of OpenVLA, $\pi_0$, and $\pi_{0.5}$ on the RGB-D tasks (Table~\ref{tab:perception-main}); the comparison with hierarchical approaches is conceptual, since we do not evaluate matched versions of their training data, embodiment, and action interfaces. The results establish improved program synthesis within the evaluated settings, while the explicit program provides a basis for inspection and validation.

\textbf{Skill-free action space.}
The synthesized policy outputs a target end-effector pose in $SE(3)$ together with a gripper command; the environment's existing control stack executes these targets through inverse kinematics and motion planning or operational-space control. The LLM generates the policy code, while standard controllers handle motion execution. This mirrors real robot stacks, in which a mature component (e.g., MoveIt) handles Cartesian-pose-to-joint IK and the policy only specifies \emph{which} pose to command. Reaching a specified pose is essentially a solved capability; the hard problem, and the one \tool{} addresses, is deciding the correct pose from sparse observations. ``Skill-free'' accordingly means that the policy does not call task-level primitives such as \texttt{grasp(obj)} or \texttt{open(drawer)} that already encode task semantics and hide the geometric reasoning; a generic \texttt{move(pose)} command is not a skill in this sense, because it carries no task-relevant semantics. This is precisely why our setting is strictly harder than API-driven Code-as-Policies.

\FloatBarrier

\section{\tool{} Algorithm}
\label{sec:pipline algorithm}

In Algorithm~\ref{alg:pipline}, we detail the execution pipeline of the \tool{} framework. We denote the initial natural language task brief description as $\mathcal{I}$, the sparse observation space as $\mathcal{O}$, the environment as $\mathcal{E}$, and the used Large Language Model as $\mathcal{M}$. The ultimate objective is to synthesize an optimized, skill-free programmatic policy $\Pi^*$. During the reasoning phase, the LLM extracts geometric ambiguities $U$ and candidate interpretations $V$ to construct a discrete semantic hypothesis space $\mathcal{H}_{\text{sem}}$. For each specific hypothesis $\alpha \in \mathcal{H}_{\text{sem}}$, the framework formulates an $\alpha$-conditioned improved task description $\mathcal{I}_\alpha$ and an anticipatory execution plan $\mathcal{P}_\alpha$. This plan yields explicitly parameterized continuous variables $\theta$ and their search bounds, guiding the generation of an initial parameterized policy $\pi_{\theta, \alpha}$ stored within a candidate pool $\mathcal{P}_{\text{pool}}$. Following black-box parameter optimization, the framework extracts the optimally tuned parameters $\theta^*$ and filters the candidates into an elite set $\mathcal{P}_{\text{elite}}$. Finally, over $K$ evolutionary rounds ($r$), each policy $\pi$ in the $\mathcal{P}_{\text{elite}}$ is visually debugged using a failure execution trace's terminal frame, generating a structurally refined policy $\pi_{\text{refined}}$. These refined policies form a new pool $\mathcal{P}_{\text{new}}$ that undergoes subsequent parameter tuning to dynamically update the elite set, culminating in the selection of the most robust policy. Please note that this algorithm provides a condensed high-level overview of the pipeline; for a comprehensive discussion of the specific methodological details, please refer to Section~\ref{Sec:Method}.

\begin{algorithm}[H]
\caption{\tool{} Execution Pipeline}
\label{alg:pipline}
\begin{algorithmic}[1]
    \Require Task description $\mathcal{I}$, Observation space $\mathcal{O}$, Environment $\mathcal{E}$, LLM $\mathcal{M}$
    \Ensure Optimized programmatic policy $\Pi^*$

    \Statex \textbf{\textit{// Phase 1: Geometric Semantic Ambiguity Reasoning}}
    \State $U \gets \mathcal{M}.\text{identify\_geometric\_ambiguities}(\mathcal{I}, \mathcal{O})$
    \State $V \gets \mathcal{M}.\text{generate\_candidate\_interpretations}(U)$
    \State $\mathcal{H}_{\text{sem}} \gets \text{Cartesian\_Product}(V)$ \Comment{Construct discrete hypothesis branches}

    \Statex \textbf{\textit{// Phase 2 \& 3: Anticipatory Planning \& Skill-Free Policy Program Generation}}
    \State $\mathcal{P}_{\text{pool}} \gets \emptyset$ \Comment{Policies Pool}
    \For{\textbf{each} hypothesis $\alpha \in \mathcal{H}_{\text{sem}}$ \textbf{in parallel}}
        \State $\mathcal{I}_\alpha \gets \mathcal{M}.\text{improve\_task\_description}(\mathcal{I}, \mathcal{O}, \alpha)$
        \State $\mathcal{P}_\alpha \gets \mathcal{M}.\text{generate\_anticipatory\_plan}(\mathcal{I}_\alpha, \mathcal{O}, \alpha)$
        \State $\theta, \text{bounds} \gets \mathcal{M}.\text{extract\_continuous\_parameters}(\mathcal{P}_\alpha)$
        \State $\pi_{\theta, \alpha} \gets \mathcal{M}.\text{generate\_skill\_free\_policy\_code}(\mathcal{P}_\alpha, \theta, \mathcal{I}_\alpha, \mathcal{O})$
        \State $\mathcal{P}_{\text{pool}} \gets \mathcal{P}_{\text{pool}} \cup \{\pi_{\theta, \alpha}\}$
    \EndFor

    \Statex \textbf{\textit{// Phase 4: Parallelized Physical Parameter Optimization}}
    \State $\mathcal{P}_{\text{elite}} \gets \emptyset$
    \State Fine tune $\theta$ for each policy in $\mathcal{P}_{\text{pool}}$ using TPE (Optuna)
    \State $\mathcal{P}_{\text{elite}} \gets \text{Top $t$ policies with tuned } \theta^* \text{ and their corresponding } \alpha$

    \Statex \textbf{\textit{// Phase 5: Hypothesis-Guided Program Evolution}}
    \For{\textbf{round} $r = 1 \dots K$}
        \State $\mathcal{P}_{\text{new}} \gets \emptyset$
        \For{\textbf{each} policy $\pi_{\alpha, \theta^*} \in \mathcal{P}_{\text{elite}}$}
            \State $\text{SR}, \text{Failure trace's terminal\_frame} \gets \text{Execute}(\pi_{\alpha, \theta^*}, \mathcal{E})$
            \If{$\text{SR} < 1.0$}
                \State \textit{// visual feedback debugging}
                \State $\pi_{\text{refined}} \gets \mathcal{M}.\text{evolve\_policy}(\pi_{\alpha, \theta^*}, \text{SR}, \text{Failure trace's terminal\_frame}, \alpha)$ 
                \State $\mathcal{P}_{\text{new}} \gets \mathcal{P}_{\text{new}} \cup \{\pi_{\text{refined}}\}$
            \EndIf
        \EndFor
        \State Fine tune $\theta$ for each policy in $\mathcal{P}_{\text{new}}$ via Optuna TPE and update $\mathcal{P}_{\text{elite}}$ with top t performers
    \EndFor

    \State \Return $\Pi^* \gets \argmax_{\pi \in \mathcal{P}_{\text{elite}}} SR(\pi)$
\end{algorithmic}
\end{algorithm}

\section{Limitations and Future Work}
\label{sec:limitation}

While \tool{} demonstrates the benefits of decoupling geometric reasoning from parameter tuning, several limitations remain.

\textbf{Dependence on geometric observations.} \tool{} uses object centers or reliable poses obtained from the observation interface. Our RGB-D evaluation estimates centers but discards unreliable object orientations, limiting fine-grained tool alignment (Appendix~\ref{sec:perception-method}). Severe occlusion and clutter remain untested. The controlled pose-noise study in Appendix~\ref{subsec:noise} shows greater sensitivity on tool-use tasks, where pose errors propagate through the tool geometry.

\textbf{No real-robot experiments.} All results are obtained in simulation (RLBench, Robosuite, and LIBERO). To approximate real-robot conditions, we evaluate \tool{} with RGB-D input and a perception module instead of simulator-provided poses (Appendix~\ref{sec:perception-method}), and under pose noise and detection dropout (Appendix~\ref{subsec:noise}). Deploying the synthesized programmatic policies on physical hardware, where contact dynamics, latency, and sensor noise differ from simulation, is left to future work.

\textbf{Failure modes of hypothesis proposal.} The framework relies on the LLM to propose candidate geometric interpretations and task-relevant parameters. If the proposals omit useful interpretations or crucial parameters, the evolution stage must find compensating policy changes or extend the candidate space using execution feedback (Appendix~\ref{subsec:hypothesis-coverage}); this recovery is driven by sparse success signals and is not guaranteed.

\textbf{Rigid-body scope.} The geometric hypotheses are currently instantiated through rigid-body transformations of object frames. Extending the formulation to deformable objects, cluttered scenes with multi-object ambiguity, and tasks that require closed-loop force or contact reasoning would require richer hypothesis families and feedback beyond binary task success, and is an important direction for future work.

\section{Experimental Supplement}
\label{sec:more-experiments}

\subsection{RLBench}
\label{subsec:rlbench}

\begin{figure}[h]
    \centering
    \includegraphics[width=1\textwidth]{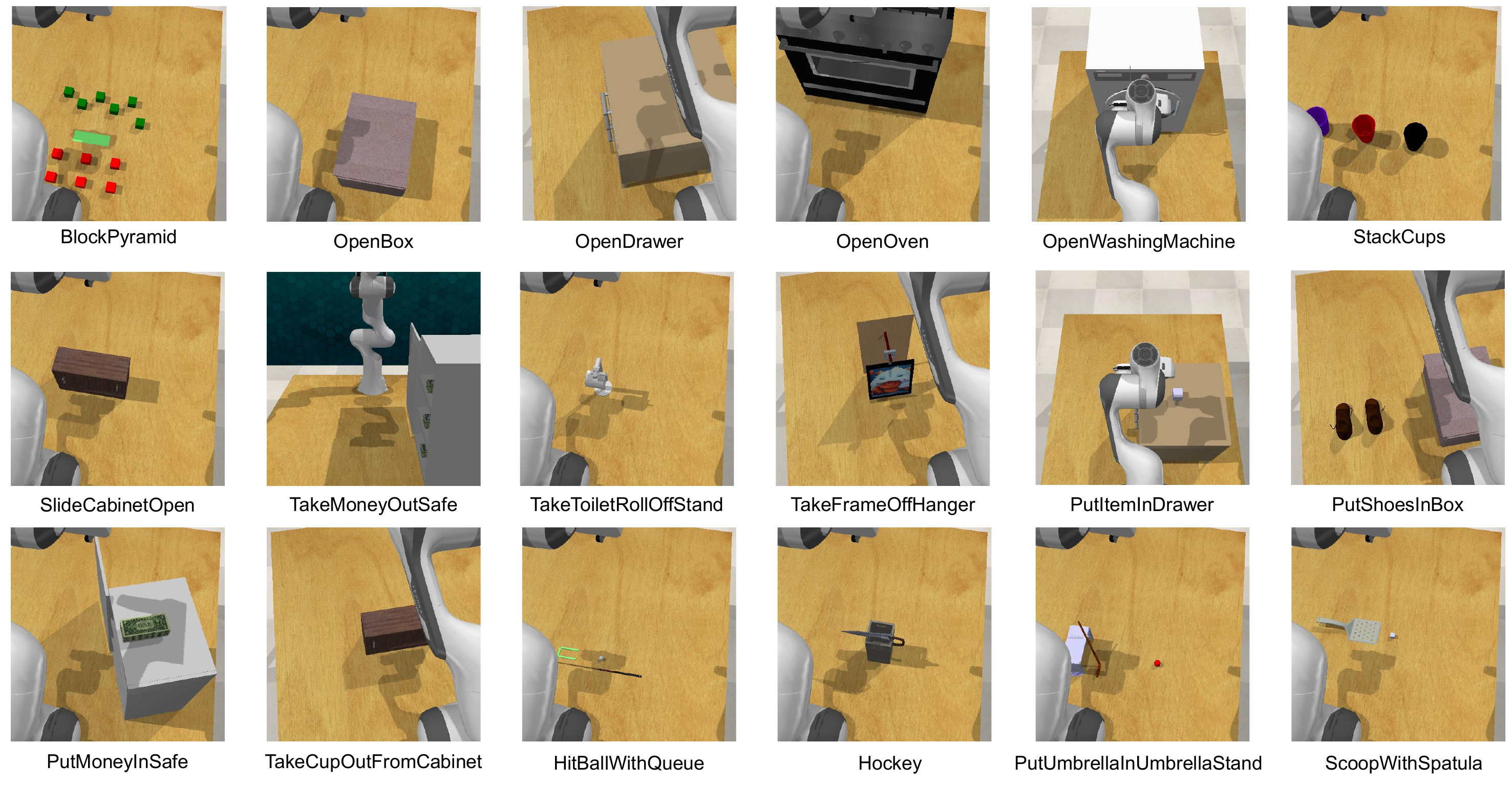}
    \caption{All 18 tasks we used for experiments: \textbf{Single Object Manipulation}: \texttt{OpenBox}, \texttt{OpenDrawer}, \texttt{OpenOven}, \texttt{OpenWashingMachine}, \texttt{SlideCabinetOpen}, \texttt{TakeMoneyOutSafe}, \texttt{TakeToiletRollOffStand}, \texttt{TakeFrameOffHanger}.
    \textbf{Long-Horizon Sequential Manipulation}: \texttt{BlockPyramid}, \texttt{PutItemInDrawer}, \texttt{PutShoesInBox}, \texttt{PutMoneyInSafe}, \texttt{StackCups}, \texttt{TakeCupOutFromCabinet}.
    \textbf{Precise Tool Use \& Indirect Manipulation}: \texttt{HitBallWithQueue}, \texttt{Hockey}, \texttt{PutUmbrellaInUmbrellaStand}, \texttt{ScoopWithSpatula}.}
    \label{fig:Tasks}
\end{figure}

Our experimental framework leverages RLBench to simulate complex robotic interactions for a wide range of tasks. RLBench utilizes the 7-degree-of-freedom Franka Emika Panda arm and it supports directly control of the end-effector pose to achieve more dexterous and complex control. At the beginning of each episode, the positions and orientations of the objects within the environment are randomly reset to ensure the robustness and generalization of the policy programs. We show the initial environment images of all 18 tasks we used for experiments in Figure~\ref{fig:Tasks}.

The tasks are organized into the following three categories:

\begin{itemize}[leftmargin=1.5em]
    \item \emph{Single Object Manipulation}:
    These tasks involve interacting with a single object whose motion is restricted by physical joints (e.g., hinges) or specific geometric contact (e.g., a roll inserted through the stand).

    \item \emph{Long-Horizon Sequential Manipulation}:
    These tasks involve multiple objects and multi-step execution, where success depends on consistently interpreting object-centric geometry across the sequence. Errors early in the process can propagate across steps and objects, leading to cascading failures and making zero-shot low-level policies highly brittle. In particular, \texttt{BlockPyramid} and \texttt{StackCups} require \textbf{loops} to enable iterative stacking behaviors.

    \item \emph{Precise Tool Use \& Indirect Manipulation:}
    This category represents a particularly challenging setting for low-level programmatic control, where the robot must use a held object as an extension of its kinematic chain to interact with a secondary target. In this indirect manipulation regime, the system is highly sensitive to geometric errors: small misalignments in the inferred tool frame or parameter estimates (both unobservable from sparse inputs) can be amplified through the tool's geometry, leading to complete task failure.

\end{itemize}

Table~\ref{tab:main_results} reports mean success rates and standard deviations across seeds for all 18 RLBench tasks.

\FloatBarrier

\subsection{Sample Efficiency Comparison}
\label{subsec: sample-efficiency}

\begin{figure*}[h]
    \centering
    \begin{subfigure}{0.32\textwidth}
        \centering
        \includegraphics[width=\linewidth]{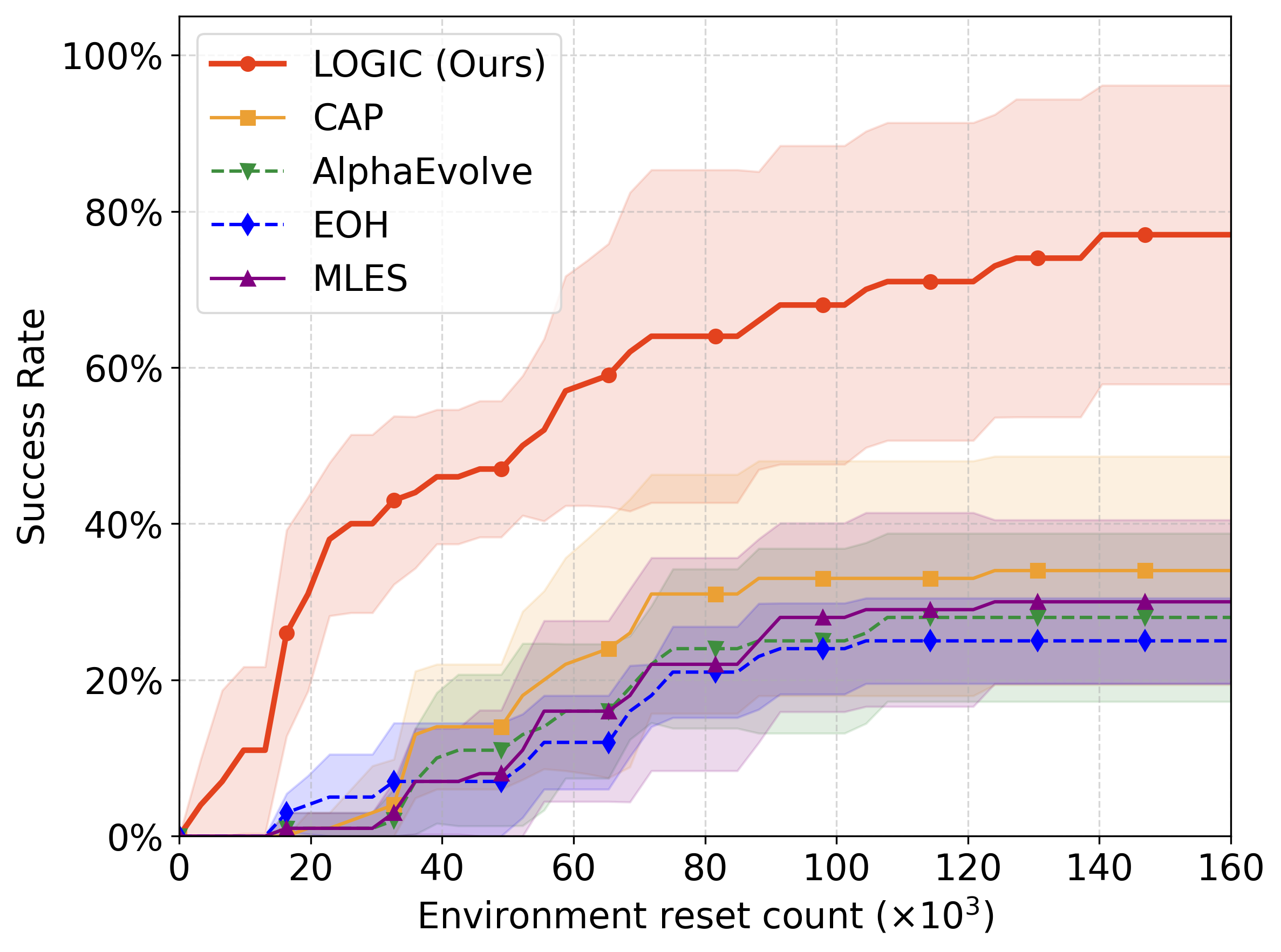}
        \caption{Hockey (Resets)}
        \label{fig:curve_resets_hockey}
    \end{subfigure}
    \hfill
    \begin{subfigure}{0.32\textwidth}
        \centering
        \includegraphics[width=\linewidth]{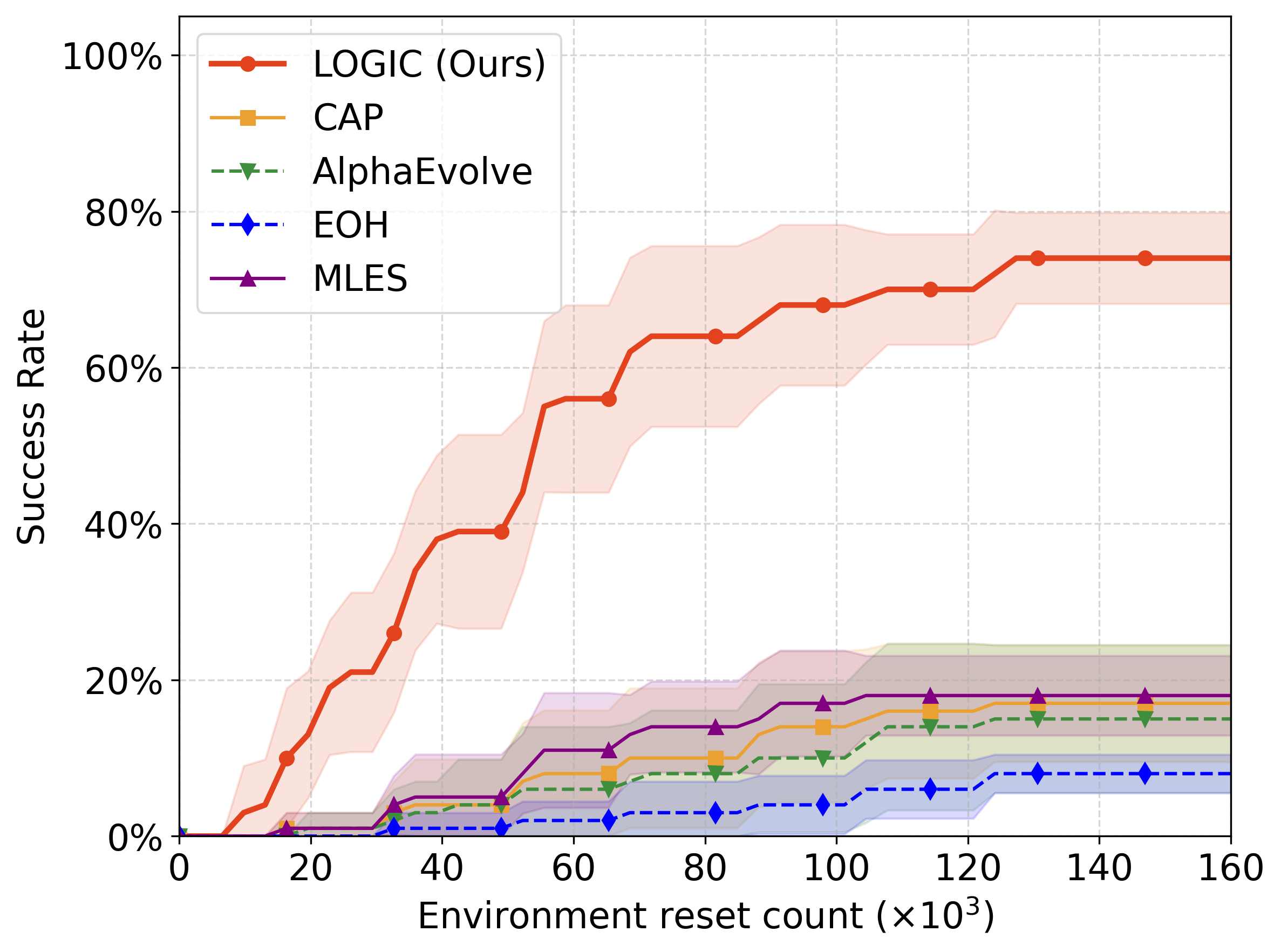}
        \caption{BlockPyramid (Resets)}
        \label{fig:curve_resets_block}
    \end{subfigure}
    \hfill
    \begin{subfigure}{0.32\textwidth}
        \centering
        \includegraphics[width=\linewidth]{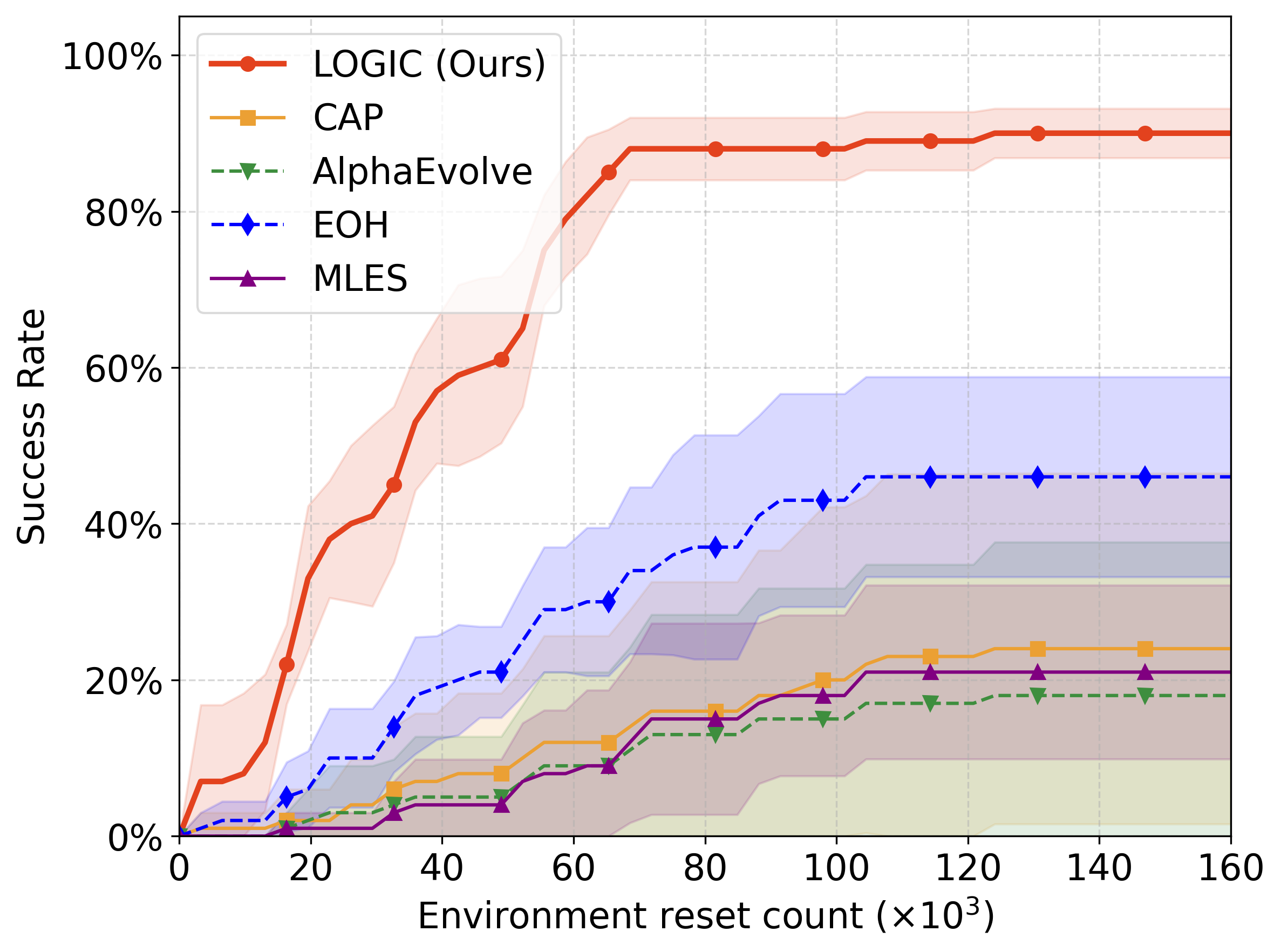}
        \caption{OpenDrawer (Resets)}
        \label{fig:curve_resets_drawer}
    \end{subfigure}

    \vspace{10pt}

    \begin{subfigure}{0.32\textwidth}
        \centering
        \includegraphics[width=\linewidth]{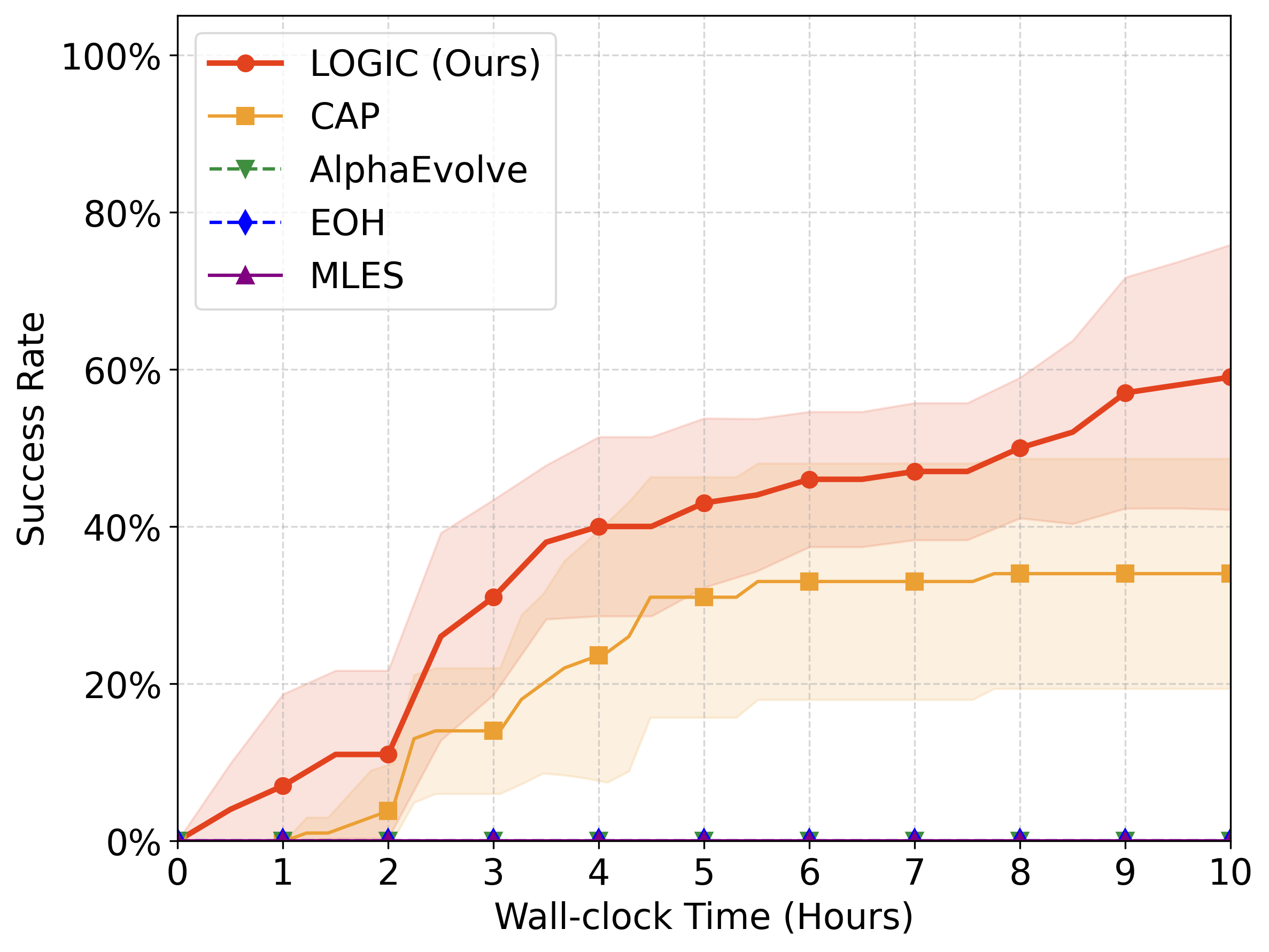}
        \caption{Hockey (Time)}
        \label{fig:curve_time_hockey}
    \end{subfigure}
    \hfill
    \begin{subfigure}{0.32\textwidth}
        \centering
        \includegraphics[width=\linewidth]{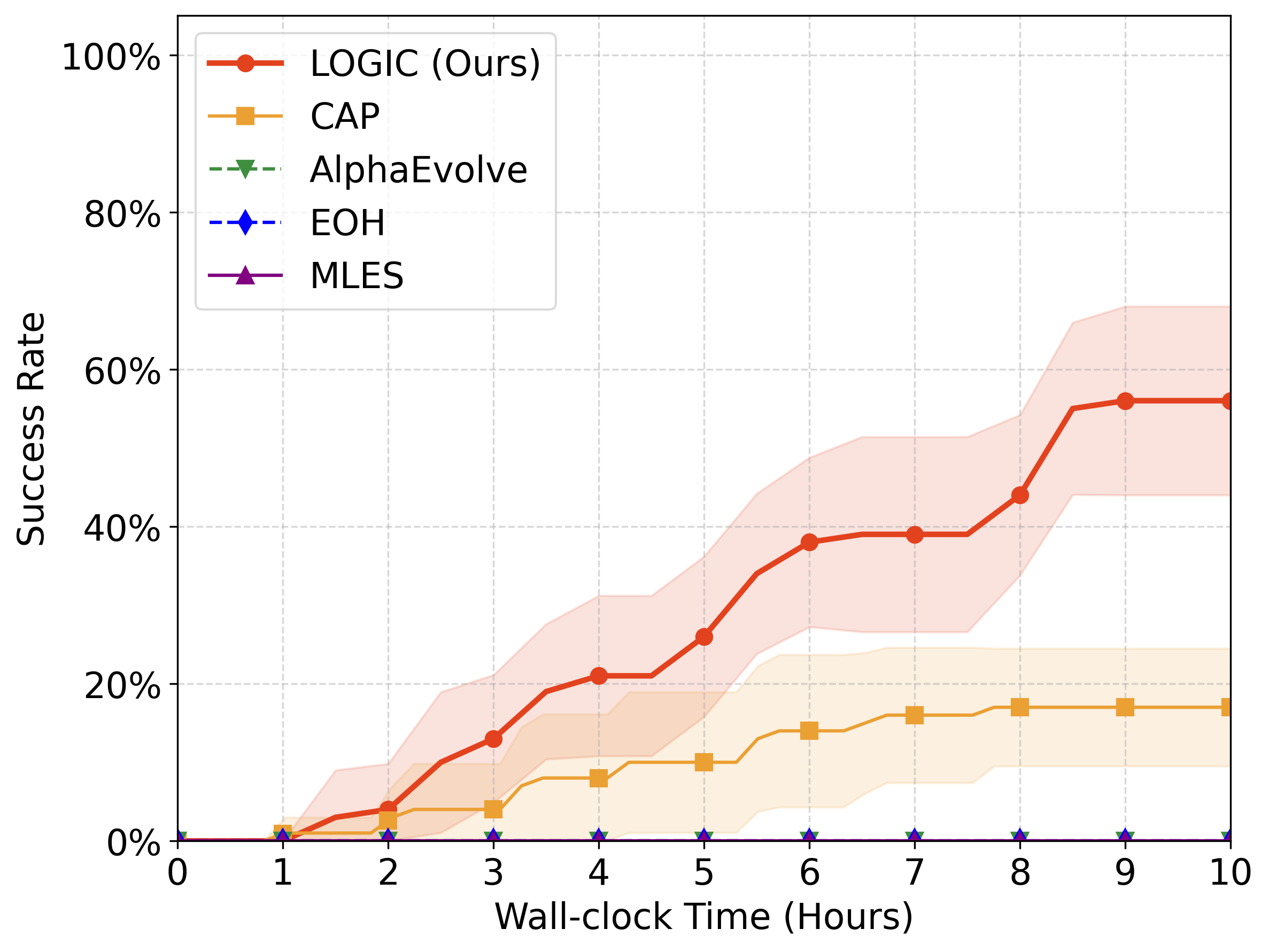}
        \caption{BlockPyramid (Time)}
        \label{fig:curve_time_block}
    \end{subfigure}
    \hfill
    \begin{subfigure}{0.32\textwidth}
        \centering
        \includegraphics[width=\linewidth]{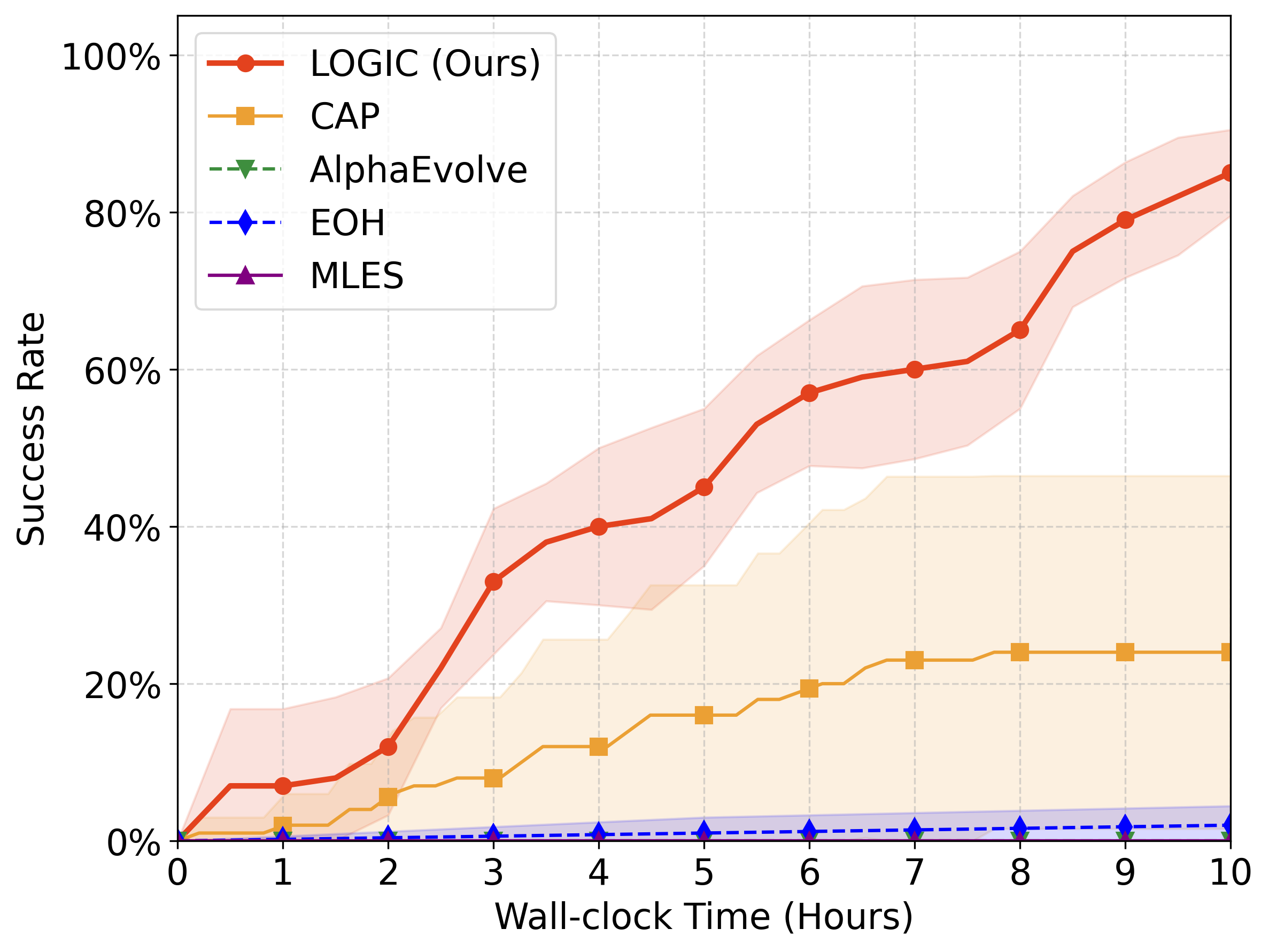}
        \caption{OpenDrawer (Time)}
        \label{fig:curve_time_drawer}
    \end{subfigure}
    \vspace{-5pt}
    \caption{Learning efficiency comparisons across three distinct tasks. The top row (a, b, c) illustrates sample efficiency measured by success rate against environment reset counts ($ \times 10^3 $). The bottom row (d, e, f) demonstrates computational efficiency measured by success rate over 10 hours of wall-clock time. \tool{} achieves significantly faster convergence and higher final performance across all metrics.}
    \label{fig:learning_curves}
    \vspace{-10pt}
\end{figure*}

Figure~\ref{fig:learning_curves} illustrates the learning progression with respect to both environment reset counts and wall-clock computation time across three representative tasks: Hockey, BlockPyramid, and OpenDrawer. As shown in the top row (Figure~\ref{fig:learning_curves}.a-c), \tool{} exhibits vastly superior sample efficiency. These results support the use of explicit geometric branches and task-relevant parameterizations to guide search toward successful policies across these tasks. 

Furthermore, the bottom row (Figure~\ref{fig:learning_curves}.d-f) highlights the practical wall-clock efficiency within a constrained 10-hour window. The advanced evolutionary baselines (e.g., AlphaEvolve, EOH, MLES) exhibit minimal progress primarily because their evolutionary paradigms necessitate strictly serial optimization. Since each generation's programmatic mutations intrinsically depend on the sequential policy optimization, their wall-clock efficiency is severely bottlenecked, restricting them to very few policies population within the time limit. While CaP can circumvent this serial bottleneck by enabling parallel policy evaluation, its reliance on rigid, hardcoded constants without structural branching quickly traps it in a suboptimal policy. In contrast, \tool{} combines explicit geometric hypothesis branching with parallelized parameter tuning. This allows our framework to simultaneously evaluate policies with different hypothesis branches to achieve near-optimal performance at a fraction of the wall-clock cost.

\subsection{Ablation Studies}
\label{subsec:ablationstudies}

To quantify the contribution of each core component, we conduct ablation studies on nine tasks by disabling key stages of the pipeline:
\begin{itemize}[leftmargin=1.5em]
    \item \textbf{w/o Geometric Semantic Ambiguity Reasoning:} We remove explicit geometric hypothesis branching in Stage~1 and repeatedly sample policies without assigning them to geometric branches. At each iteration, the LLM performs Physical Parameter Ambiguity Identification via Anticipatory Planning and samples a policy using the resulting parameterization; TPE then optimizes the policy parameters. Parameter identification is performed anew for each sampled policy, allowing both the policy logic and its parameterization to vary across iterations. Sampling proceeds under the same overall search budget as the full method, with the same per-policy TPE settings and visual-feedback evolution stage. This comparison evaluates the contribution of organizing policy search around explicit geometric hypotheses beyond diversity from repeated planning and policy sampling.
    \item \textbf{w/o Physical Parameter Ambiguity Identification:} We retain the geometric hypothesis branches from Stage~1 and generate policies conditioned on each branch's geometric interpretation. Within each branch, anticipatory planning is retained, but the LLM is not prompted to explicitly identify ambiguous physical quantities or expose them as tunable parameters in Stage~2. The resulting policies contain hardcoded numerical constants, which are extracted via regex after generation and lifted into tunable parameters for TPE optimization. Geometric branching, parameter optimization, and visual-feedback evolution are thus retained; this ablation evaluates the contribution of identifying task-relevant physical parameters during planning.
    \item \textbf{w/o Evolution:} We remove the visual feedback-driven refinement in Stage 5.
\end{itemize}

Table~\ref{tab:ablation} in Section~\ref{Sec:Experiments} reports the results on nine tasks, six with simulator-provided states and three under RGB-D perception. Replacing explicit geometric branching with diverse policy sampling lowers the average success rate from $0.82$ to $0.46$, for example from $0.90$ to $0.53$ on \texttt{OpenDrawer}, from $0.65$ to $0.20$ on \texttt{PutItemInDrawer}, and from $0.93$ to $0.44$ on turning on the LIBERO stove. With anticipatory planning, parameter generation, optimization, evolution, and the total search budget held fixed, these results support the benefit of explicitly structuring policy diversity around geometric interpretations.

Removing physical parameter ambiguity identification also degrades performance, lowering the average success rate to $0.66$. This shows that explicitly reasoning about environmental ambiguity by identifying which quantities are unknown (e.g., distances to functional parts or safe approach offsets) and exposing them as tunable parameters yields a well-structured optimization space, whereas post hoc extraction of hardcoded constants leaves the search poorly aligned with the task.

Finally, the \textit{w/o Evolution} ablation shows that visual feedback-driven refinement provides additional gains, raising the average success rate from $0.75$ to $0.82$. Execution feedback exposes concrete failure modes (e.g., misalignment, premature contact, or overshoot), enabling the LLM to make targeted code updates that correct residual errors and improve robustness.

\subsection{Baselines with Parameter Identification}
\label{subsec:explicit-params}

To further examine the role of geometric branching, we equip each baseline with physical parameter ambiguity identification as in \tool{}, replacing regular-expression extraction, and let it generate diverse programs under the same budget without geometric branching. Table~\ref{tab:explicit-params} reports the results on six ablation tasks, three of which use RGB-D perception. \tool{} still performs best on every task.

\begin{table}[H]
\footnotesize
\centering
\caption{Baselines with physical parameter ambiguity identification, under the same budget as \tool{}.}
\label{tab:explicit-params}
\vspace{1pt}
\adjustbox{width=0.99\textwidth}{
\begin{tabular}{l|c|cccc}
    \toprule
    \textbf{Task} & \textbf{\tool{}} & \textbf{CaP} & \textbf{AlphaEvolve} & \textbf{EOH} & \textbf{MLES} \\
    \midrule
    TakeMoneyOutSafe   & $\mathbf{0.67} \pm 0.35$ & $0.16 \pm 0.17$ & $0.13 \pm 0.19$ & $0.24 \pm 0.33$ & $0.20 \pm 0.06$ \\
    PutItemInDrawer    & $\mathbf{0.65} \pm 0.23$ & $0.21 \pm 0.16$ & $0.26 \pm 0.24$ & $0.45 \pm 0.14$ & $0.24 \pm 0.14$ \\
    ScoopWithSpatula   & $\mathbf{0.83} \pm 0.09$ & $0.30 \pm 0.27$ & $0.49 \pm 0.17$ & $0.46 \pm 0.13$ & $0.62 \pm 0.13$ \\
    \midrule
    open the microwave (RLBench) & $\mathbf{0.86} \pm 0.03$ & $0.42 \pm 0.16$ & $0.56 \pm 0.20$ & $0.60 \pm 0.14$ & $0.73 \pm 0.12$ \\
    stack the cube (Robosuite)   & $\mathbf{1.00} \pm 0.00$ & $0.94 \pm 0.02$ & $0.98 \pm 0.03$ & $0.98 \pm 0.03$ & $0.98 \pm 0.02$ \\
    turn on the stove (LIBERO)   & $\mathbf{0.93} \pm 0.01$ & $0.58 \pm 0.16$ & $0.87 \pm 0.04$ & $0.73 \pm 0.12$ & $0.84 \pm 0.03$ \\
    \midrule
    \textbf{Average (6 tasks)} & $\mathbf{0.82}$ & $0.44$ & $0.55$ & $0.58$ & $0.60$ \\
    \bottomrule
\end{tabular}
}
\end{table}

\subsection{Impact of different LLM models}
\label{subsec:ImpactofModel}

We evaluate the scalability of \tool{} across various LLM backbones on three representative tasks. The results in Table~\ref{tab:Model-Impact} demonstrate that \tool{} scales effectively with model capability, as GPT-5 and GPT-5.4 achieve the highest average success rates ($0.83$ and $0.82$). At the same time, the narrow performance gap between the standard and ``mini'' variants indicates that our structural hypothesis-driven reasoning provides a robust foundation that ensures high performance even with smaller models. This balance confirms that while our framework can leverage the superior reasoning of advanced backbones to reach peak performance, it simultaneously lowers the dependency on raw model scale for synthesizing reliable low-level policies.

\begin{table*}[h]
\small
\caption{Performance comparison between different LLM models on average task Success Rate (SR) over 5 seeds.}
\label{tab:Model-Impact}
\vspace{5pt}
\centering
\adjustbox{max width=0.99\textwidth}{
\begin{tabular}{l|ccc|c}
    \toprule
    \textbf{Model} & \textbf{OpenDrawer} & \textbf{BlockPyramid} & \textbf{Hockey} & \textbf{Average} \\
    \midrule
    gpt-5-mini     & $0.90 \pm 0.03$ & $0.74 \pm 0.06$ & $0.76 \pm 0.19$ & $0.80$ \\
    gpt-5          & $0.92 \pm 0.03$ & $\mathbf{0.76} \pm 0.02$ & $\mathbf{0.80} \pm 0.04$ & $\mathbf{0.83}$ \\
    gpt-5.4-mini   & $0.92 \pm 0.01$ & $0.72 \pm 0.16$ & $0.78 \pm 0.06$ & $0.81$ \\
    gpt-5.4        & $\mathbf{0.94} \pm 0.01$ & $0.73 \pm 0.10$ & $0.79 \pm 0.03$ & $0.82$ \\

    \bottomrule
\end{tabular}
}
\end{table*}

We further run \tool{} and all four baselines with GPT-6 Astra on six tasks, three with simulator-provided states and three under RGB-D perception (Table~\ref{tab:gpt6}). With the same backbone, \tool{} achieves the best result on every task, with an average of $0.86$ compared with $0.59$ to $0.68$ for the baselines. \tool{} with \texttt{gpt-5-mini} ($0.82$) also exceeds every baseline equipped with GPT-6 Astra. The stronger model improves the baselines, but quantities such as which local axis points toward a tool head or on which side a hinge lies are not determined by the task description and sparse observations, so a single generated program still commits to one interpretation. This agrees with the VLM-judge study in Appendix~\ref{subsec:vlm-judge}.

\begin{table*}[h]
\small
\caption{Success rates with GPT-6 Astra as the backbone of \tool{} and all baselines. \tool{} (gpt-5-mini) results are taken from Tables~\ref{tab:main_results} and~\ref{tab:perception-main}; GPT-6 Astra results are mean $\pm$ std over 3 seeds with 50 held-out episodes per seed. The last three tasks use RGB-D perception.}
\label{tab:gpt6}
\vspace{5pt}
\centering
\adjustbox{max width=0.99\textwidth}{
\begin{tabular}{l|cc|cccc}
    \toprule
    & \textbf{\tool{}} & \textbf{\tool{}} & \textbf{CaP} & \textbf{AlphaEvolve} & \textbf{EOH} & \textbf{MLES} \\
    \textbf{Task} & \textbf{(gpt-5-mini)} & \textbf{(GPT-6 Astra)} & \textbf{(GPT-6 Astra)} & \textbf{(GPT-6 Astra)} & \textbf{(GPT-6 Astra)} & \textbf{(GPT-6 Astra)} \\
    \midrule
    TakeMoneyOutSafe   & $0.67 \pm 0.35$ & $\mathbf{0.70} \pm 0.11$ & $0.37 \pm 0.08$ & $0.40 \pm 0.28$ & $0.53 \pm 0.06$ & $0.22 \pm 0.17$ \\
    PutItemInDrawer    & $0.65 \pm 0.23$ & $\mathbf{0.72} \pm 0.03$ & $0.44 \pm 0.10$ & $0.56 \pm 0.14$ & $0.52 \pm 0.04$ & $0.66 \pm 0.18$ \\
    ScoopWithSpatula   & $0.83 \pm 0.09$ & $\mathbf{0.88} \pm 0.08$ & $0.32 \pm 0.12$ & $0.45 \pm 0.15$ & $0.64 \pm 0.06$ & $0.42 \pm 0.28$ \\
    \midrule
    open the microwave (RLBench) & $0.86 \pm 0.03$ & $\mathbf{0.91} \pm 0.08$ & $0.82 \pm 0.07$ & $0.64 \pm 0.09$ & $0.70 \pm 0.06$ & $0.85 \pm 0.14$ \\
    stack the cube (Robosuite)   & $\mathbf{1.00} \pm 0.00$ & $\mathbf{1.00} \pm 0.00$ & $0.98 \pm 0.03$ & $\mathbf{1.00} \pm 0.00$ & $\mathbf{1.00} \pm 0.00$ & $\mathbf{1.00} \pm 0.00$ \\
    turn on the stove (LIBERO)   & $0.93 \pm 0.01$ & $\mathbf{0.97} \pm 0.04$ & $0.63 \pm 0.02$ & $0.92 \pm 0.09$ & $0.68 \pm 0.11$ & $0.64 \pm 0.22$ \\
    \midrule
    \textbf{Average} & $0.82$ & $\mathbf{0.86}$ & $0.59$ & $0.66$ & $0.68$ & $0.63$ \\
    \bottomrule
\end{tabular}
}
\end{table*}

\section{\tool{} under the Perception Setting}
\label{sec:perception-method}

\subsection{Perception Module and Policy Generation}
\label{subsec:perception-world-hypotheses}

\begin{figure}[htbp]
    \centering
    \includegraphics[width=\textwidth]{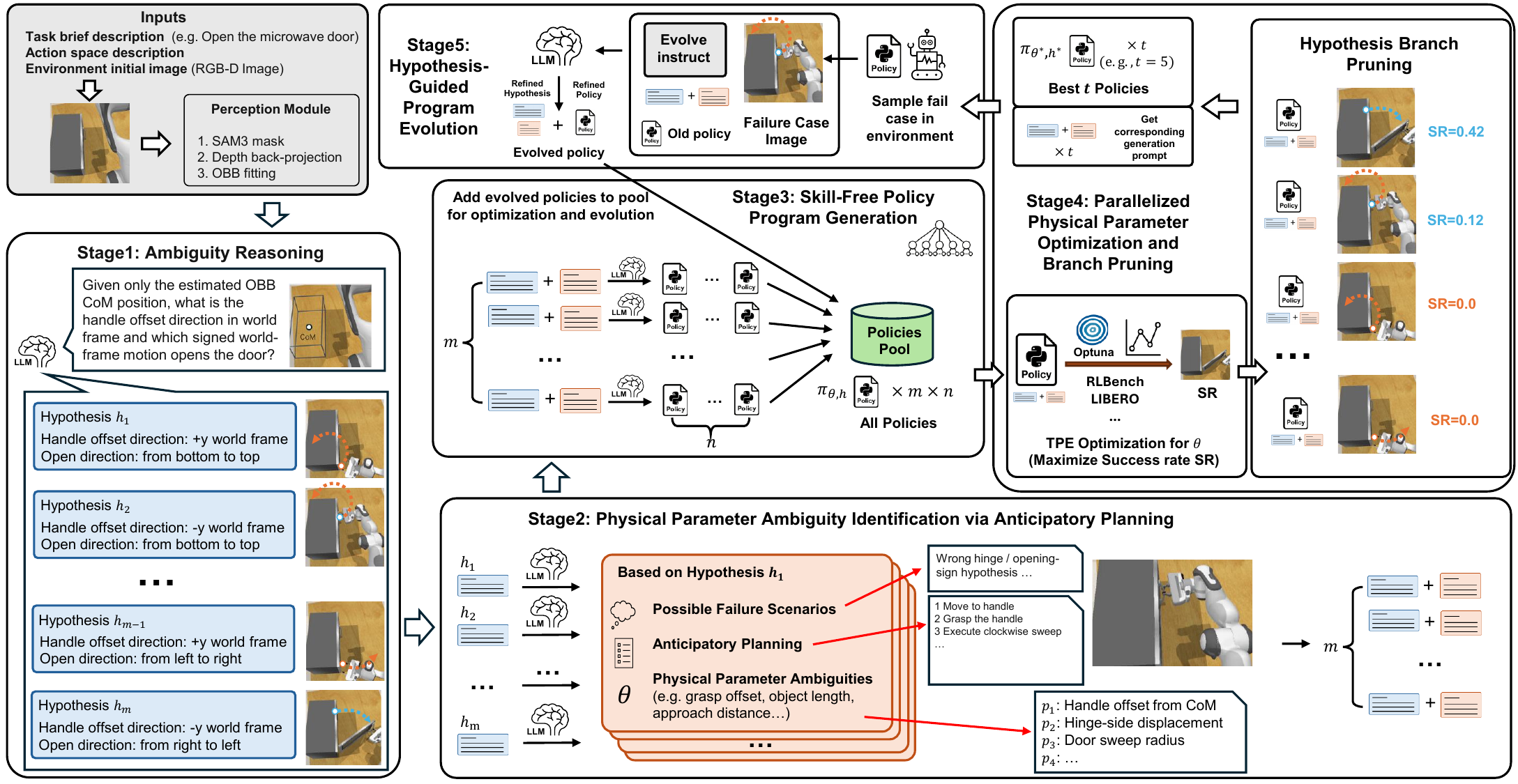}
    \caption{\tool{} under the perception setting. The perception module estimates an object center from RGB-D images. \tool{} proposes handle-offset and opening-motion hypotheses in the world frame, generates policies, and optimizes their parameters. The best $t$ policies then enter evolution, where failure feedback can revise both their hypotheses and code. The revised policies return to the pool for further optimization and selection.}
    \label{fig:method-perception}
\end{figure}

We evaluate the same synthesis procedure using geometric information obtained from RGB-D images. We adopt the perception module and low-level control interface of CaP-X~\citep{fu2026capx}, but remove its grasp-pose network so that the generated policy must compute the gripper targets itself. The policy has access to images, camera calibration, and robot state, but not ground-truth object poses or articulation states. Figure~\ref{fig:method-perception} shows how \tool{} uses this interface to open a microwave.

The perception module has three main steps. First, SAM3 takes a text prompt naming the object and produces a mask in the RGB image. Second, the masked depth pixels are back-projected into 3D using the camera intrinsics and transformed into the robot's world frame using the camera extrinsics. Third, the resulting point cloud is filtered and subsampled, and Open3D fits an oriented bounding box (OBB). Its center serves as an estimate of the object's CoM position, although a box fitted to visible surfaces need not coincide with the physical center of mass. The world frame is centered at the robot base, with $+x$ forward, $+y$ to the robot's left, and $+z$ upward.

The OBB also provides an orientation, but its axes can change order or sign when the observed surface changes, especially for nearly symmetric objects. A hypothesis such as ``the handle lies along the local $+y$ axis'' would then refer to different physical directions across observations. \tool{} therefore uses only the estimated center from the OBB and discards its orientation, expressing hypotheses directly in the world frame. This follows the observation-dependent hypothesis formulation described in Section~\ref{subsec:branching}.

Consider opening the microwave in Figure~\ref{fig:method-perception}. Knowing its center does not specify where to grasp the handle or how to move it around the hinge. The image may suggest that the door should be pulled outward, but the program still needs a contact point and a signed opening trajectory in world coordinates. Stage~1 identifies these ambiguities in interaction geometry and proposes hypotheses, such as a handle offset along world $+y$ or $-y$, paired with different opening motions. Each hypothesis guides Stage~2 in planning the approach, grasp, and door motion, and in identifying parameters such as the handle offset, hinge displacement, and sweep radius. Stage~3 generates policies from these plans, and Stage~4 uses TPE to tune their parameters and rank them by execution success. The search procedure of Figure~\ref{fig:method} therefore applies to hypotheses about interaction locations and articulation as well as to interpretations of local axes.

The available geometry also limits the tasks this interface can support. Fine-grained tool alignment in tasks such as Hockey requires accurate object orientation so that a hypothesized local alignment can track the object when computing the gripper target. Our current perception module does not provide that accuracy, and world-frame hypotheses based on an estimated center do not supply the missing orientation information. CaP-Agent0 shares this interface and is subject to the same observation limitation.

\subsection{Hypothesis Refinement}
\label{subsec:perception-hypothesis-refinement}

An incorrect hypothesis need not fail on every trial. In Figure~\ref{fig:method-perception}, a policy assumes ``handle offset direction: $-y$ world frame'' and ``open direction: from bottom to top.'' Although the door does not open by lifting, the gripper can exert an outward pull while attempting this motion and occasionally drag the door open. These incidental successes give the policy a nonzero success rate, which can be enough to place it among the best $t$ candidates retained for evolution. Its inclusion in the pool therefore reflects some useful behavior, such as reaching and engaging the handle, without establishing that the assumed opening motion is correct.

Stage~5 uses the failed executions to reconsider that motion. The LLM receives the policy code, the prompt containing its original hypothesis, its success rate, and the final image of a failed trial. Reading the image together with the code allows it to compare the intended trajectory with the resulting door and gripper configuration, and to consider whether the failure arose from missing the handle or from moving it in the wrong way. In this example, the upward trajectory does not follow the door's rotation about its hinge. The correction is to replace the bottom-to-top assumption with an outward sweep around the hinge, rather than simply increase the lifting distance. The policy must change with the hypothesis: its waypoints should maintain contact with the handle while following the door's arc, with the hinge displacement and sweep radius exposed for optimization.

The revised policy returns to the pool for parameter optimization and evaluation. This process preserves useful parts of the old program while changing the assumption responsible for its failures. If the revised motion was not represented in the original hypotheses, the resulting policy introduces a new branch. Evolution can thus extend the initial search as well as improve policies within an existing branch; subsequent rollouts determine whether the proposed correction succeeds.

\subsection{Experiments}
\label{subsec:perception-pipeline}

We evaluate this setting on 20 tasks: 7 from RLBench, 2 from Robosuite, and 11 from LIBERO. The 13 Robosuite and LIBERO environments are adopted from CaP-X, and the RLBench tasks are ported to the same interface. \tool{}, CaP, and CaP-Agent0 receive the same task descriptions and API documentation and use the same perception tools. All methods, including the VLA policies, are evaluated on 50 held-out episodes per task. These episodes are disjoint from the initializations used for policy optimization and selection.

\tool{} identifies task-relevant information left ambiguous by the observations, proposes hypotheses about it, and generates and optimizes policies under those hypotheses. These ambiguities can concern interaction locations, articulation, spatial relationships, or other assumptions needed to execute the task; directions are one example. CaP generates code through the same interface; we lift its hard-coded numerical constants into parameters and optimize them with the same TPE routine. Both methods use a fixed trial budget, stop optimization early when a policy solves all optimization initializations, and abandon policies that fail persistently. The selected policy is the one with the highest optimization-set success rate. This gives CaP parameter search beyond the single-shot execution reported in CaP-X.

CaP-Agent0 is the reference agent supplied with CaP-X. It generates a code block, executes it, and receives the execution output together with a textual description of the visual change, produced by a vision-language module comparing the observations before and after execution. It then revises the code or declares completion, for at most ten feedback rounds within an episode and without resets between rounds. We use the original trial loop and run the agent zero-shot, without its parallel ensemble. In this 10-round baseline, CaP-Agent0 does not perform TPE search; its adaptation occurs through these feedback rounds.

Table~\ref{tab:perception-main} in Section~\ref{Sec:Experiments} shows that \tool{} achieves the highest average success rate, with particularly strong gains on tasks such as opening microwaves and drawers. In these tasks, the estimated object center alone does not specify where to make contact or how to move the object. \tool{} explores alternative assumptions about this missing information, generates policies under each assumption, and uses execution feedback to select and refine them. The results suggest that this search helps turn incomplete perceptual observations into effective manipulation policies.

The methods also spend computation differently. Table~\ref{tab:perception-budget} compares their per-task budgets. With 10 feedback rounds, CaP-Agent0 uses about $19\times$ as many LLM requests and $31\times$ as many tokens as \tool{}, whereas \tool{} uses more environment interaction to optimize candidate policies. Extending feedback increases both the LLM and environment budgets, while adding TPE increases the environment budget without additional LLM calls.

\begin{table}[h]
\small
\caption{Approximate per-task budgets for the perception evaluation. All budgets are averaged over 20 tasks with 50 evaluation episodes per task. Environment steps count high-level environment interactions rather than low-level simulator physics steps.}
\label{tab:perception-budget}
\vspace{5pt}
\centering
\adjustbox{max width=0.99\textwidth}{
\begin{tabular}{l|cccc}
    \toprule
    \textbf{Budget} & \textbf{\tool{}} & \shortstack{\textbf{Agent0 /}\\\textbf{10 feedback}\\\textbf{rounds}} & \shortstack{\textbf{Agent0 /}\\\textbf{100 feedback}\\\textbf{rounds}} & \shortstack{\textbf{Agent0 /}\\\textbf{10 feedback}\\\textbf{rounds + TPE}} \\
    \midrule
    LLM requests                & $\sim$29    & $\sim$560  & $\sim$5.6K & $\sim$560 \\
    LLM tokens (input + output) & $\sim$0.22M & $\sim$6.9M & $\sim$69M  & $\sim$6.9M \\
    Environment steps           & $\sim$2.7M  & $\sim$0.25M & $\sim$2.5M & $\sim$2.7M \\
    \bottomrule
\end{tabular}
}
\end{table}

The larger interaction budget of \tool{} relative to the 10-round baseline raises the question of whether additional environment steps can close the success-rate gap. We examine two controls on all 20 tasks. Increasing Agent0's feedback limit from 10 to 100 rounds gives it more opportunities to inspect failures and revise its code. Applying TPE to the policy produced after 10 feedback rounds instead searches its numerical parameters without additional LLM calls or \tool{}'s hypothesis search. Table~\ref{tab:perception-budget} compares the controls at environment-step budgets similar to \tool{}, with a larger LLM budget for the 100-round variant. Table~\ref{tab:perception-main} reports their success rates. With 100 feedback rounds, Agent0 improves its average success rate from $0.44$ to $0.62$, and applying TPE raises it to $0.68$, while \tool{} reaches $0.86$ and achieves the best or tied-best result on 17 of the 20 tasks. The largest differences occur on articulated objects, such as the LIBERO top drawer ($0.98$ vs.\ $0.04$ and $0.25$) and the LIBERO microwave ($0.97$ vs.\ $0.26$ and $0.46$), where the estimated center does not specify the contact location or the opening motion. Agent0 with 100 feedback rounds is better on three RLBench closing tasks. Together, the budget comparison and success rates support the benefit of \tool{}'s hypothesis search: it achieves the highest average success rate while requiring fewer LLM calls and tokens than either control.

\textbf{Comparison with VLA policies.} We also compare with two VLA policies, using their publicly released checkpoints fine-tuned on LIBERO without additional training: OpenVLA~\citep{kim2024openvla} (\texttt{openvla-7b-finetuned-libero-goal}) and $\pi_{0.5}$~\citep{intelligence2025pi05} (\texttt{pi05\_libero}). Each policy is evaluated on 50 held-out episodes per task over 3 seeds. Table~\ref{tab:perception-main} shows that \tool{} achieves the highest average success rate ($0.86$ vs.\ $0.27$ and $0.37$) and the best or tied-best result on 18 of the 20 tasks. On LIBERO tasks close to the demonstrations used for fine-tuning, such as placing the bowl, tomato sauce, orange juice, and wine bottle, the VLA policies are strong, and \tool{} reaches $0.95$ to $1.00$ without demonstrations. The VLA policies rarely succeed on LIBERO tasks that require reasoning about articulation and contact locations, such as opening the top drawer or the microwave, and on the RLBench and Robosuite tasks, whose scenes differ from their fine-tuning data. Adapting them to such tasks would require task-specific demonstrations, whereas \tool{} synthesizes a controller for each task from its description and execution rollouts.

\FloatBarrier
\subsection{Robustness to Pose Noise}
\label{subsec:noise}

The RGB-D evaluation above includes errors from segmentation and OBB fitting. To examine sensitivity to observation error separately, we also perturb the simulator-provided poses used in the main setting. This experiment retains an object orientation and does not use the perception module. We add zero-mean Gaussian noise with $\sigma=1$\,cm to positions and Gaussian angular noise with $\sigma=5^{\circ}$ to orientations, and independently drop each object from the observation with probability $0.05$. Only the policy observations are changed; simulator physics is unchanged. We rerun the full \tool{} pipeline and CaP through the same observation wrapper.

\begin{table}[h]
\small
\caption{Success rate under perception noise (position noise $\sigma = 1$\,cm, orientation noise $\sigma = 5^{\circ}$, detection dropout $p = 0.05$), applied only to the poses observed by the policy. Mean $\pm$ std over 5 seeds (50 held-out episodes per seed).}
\label{tab:noise}
\vspace{5pt}
\centering
\begin{tabular}{l|cc|cc}
    \toprule
    \textbf{Task} & \textbf{\tool{} (clean)} & \textbf{\tool{} (+noise)} & \textbf{CaP (clean)} & \textbf{CaP (+noise)} \\
    \midrule
    OpenDrawer   & $0.90 \pm 0.03$ & $\mathbf{0.78} \pm 0.08$ & $0.24 \pm 0.21$ & $0.14 \pm 0.10$ \\
    Hockey       & $0.76 \pm 0.19$ & $\mathbf{0.53} \pm 0.18$ & $0.28 \pm 0.15$ & $0.03 \pm 0.02$ \\
    BlockPyramid & $0.74 \pm 0.06$ & $\mathbf{0.60} \pm 0.10$ & $0.17 \pm 0.08$ & $0.10 \pm 0.08$ \\
    \bottomrule
\end{tabular}
\end{table}

As Table~\ref{tab:noise} shows, \tool{} remains above CaP on all three tasks under noise. Its largest drop is on \texttt{Hockey}, from $0.76$ to $0.53$, where small pose errors affect both the grasp and the projected position of the stick's head. This agrees with the geometric dependence described in Section~\ref{Sec:motivation}: searching over hypotheses helps resolve missing directional information, but the resulting actions still depend on the accuracy of the available observations.

\section{Additional Experiments and Discussion}
\label{sec:additional-experiments}

The main experiments compare the success of the final policies. To better understand these results, we examine how branch selection and evolution affect policy search, test transfer to another simulator, and measure the computation required. These studies assess the search procedure as well as the policies it produces.

\subsection{Held-Out Evaluation Protocol}
\label{subsec:heldout}

The best hypothesis--parameter pair $(\alpha^*, \theta^*)$ in Eq.~\eqref{eq:selection} is selected on an \emph{optimization set} of environment initializations: the TPE trials and the final selection across hypotheses only use rollouts drawn from this set (20 rollouts per trial; Appendix~\ref{Sec:hyperparameters}). For the simulator-state RLBench and Robosuite studies, success rates are measured on a \emph{disjoint held-out set} of 50 randomized initializations per seed, over 5 seeds, that is never used for parameter tuning or hypothesis selection. Baselines in these studies use the identical split and the identical tune-and-select routine (their hard-coded constants are lifted into tunable parameters as described in Section~\ref{Sec:Experiments}). The ranking of candidates in every evolution round, including the choice of the top $t$ policies that enter refinement, also uses only optimization-set rollouts. The program is frozen after the last evolution round: the candidate with the highest optimization-set success rate in the final elite set is fixed together with its tuned parameters and then run on the held-out initializations. For \tool{} (w/o Evol.), the program is frozen after Stage~4 by Eq.~\eqref{eq:selection}. Table~\ref{tab:main_results} reports held-out performance under this protocol. The separate perception protocol is described in Appendix~\ref{subsec:perception-pipeline}.

\subsection{Can VLM-Based Branch Selection Replace Hypothesis Branching?}
\label{subsec:vlm-judge}

\tool{} keeps every geometric hypothesis as a separate branch, executes all of them, and prunes the branches whose policies fail (Section~\ref{subsec:optimization}). A natural alternative is to skip the branching and let a strong VLM inspect the candidate policies and commit to the single interpretation that looks right. We test this alternative directly, giving the VLM every advantage we could provide. For each task we generate one policy per geometric hypothesis, exactly as in Stage~3 of \tool{}. The VLM (GPT-5.4) is then shown, for every hypothesis, the policy code, its measured success rate, and renderings from three cameras captured at the end of each policy sub-stage, and it selects the best hypothesis. The selected hypothesis then receives the same optimize-and-evolve budget as \tool{}: over five rounds, six candidate policies are generated and TPE-optimized, the best one is kept, and the VLM inspects that policy's success rate and three-camera renderings to refine the hypothesis, policy structure, and parameters that seed the next round. The only difference from \tool{} is therefore that a single interpretation chosen by the VLM is pursued, instead of branching over all hypotheses and pruning them by their execution results.

\begin{table}[h]
\small
\caption{Final success rate when a VLM (GPT-5.4) selects a single geometric interpretation (select-then-optimize) versus hypothesis branching with execution-based pruning (\tool{}). Both pipelines use the same optimization and evolution budget. Mean $\pm$ std over 5 seeds.}
\label{tab:vlm-judge}
\vspace{5pt}
\centering
\begin{tabular}{l|cc}
    \toprule
    \textbf{Task} & \textbf{VLM-judge (select-then-optimize)} & \textbf{\tool{}} \\
    \midrule
    OpenDrawer   & $0.37 \pm 0.11$ & $\mathbf{0.90} \pm 0.03$ \\
    Hockey       & $0.18 \pm 0.09$ & $\mathbf{0.76} \pm 0.19$ \\
    BlockPyramid & $0.09 \pm 0.06$ & $\mathbf{0.74} \pm 0.06$ \\
    \bottomrule
\end{tabular}
\end{table}

Table~\ref{tab:vlm-judge} shows a large gap in task success. Across tasks, the VLM selects the correct interpretation in roughly one third of the cases and is frequently \emph{confidently wrong}: its stated confidence is essentially uncorrelated with correctness. Many candidates appear plausible in the renderings while differing in object-centric axis semantics, grasp offsets, approach distances, or collision clearances. Under this protocol, exploring multiple hypothesis-conditioned branches yields more successful policies than committing to the VLM-selected branch. The task-success comparison evaluates the utility of these search strategies; it does not establish that the highest-scoring policy recovers the true geometric interpretation.

\subsection{Generalization to a Second Simulator: Robosuite}
\label{subsec:robosuite}

We additionally evaluate \tool{} on Robosuite~\citep{zhu2020robosuite}, a MuJoCo-based~\citep{todorov2012mujoco} manipulation benchmark that provides a different set of tasks from RLBench. Low-level control uses Robosuite's continuous Operational Space Controller (OSC): the policy outputs 6-DoF end-effector targets and gripper commands, and no skill primitives are available. The full \tool{} pipeline (hypothesis generation, parameterized policy generation, TPE optimization, and evolution) runs end-to-end. We compare against CaP, AlphaEvolve, EOH, and MLES under the identical interface, using 5 seeds per task (Table~\ref{tab:robosuite}). The three tasks involve the following geometric ambiguities and control parameters:

\begin{itemize}
    \item \texttt{Door}: Only the positions of the door and handle are observed, without orientation. The hinge side, and hence the arc along which the handle must be pulled, is latent; pulling in the wrong direction fails to open the door. \tool{} generates policies under alternative hinge-side and opening-direction hypotheses and selects them by execution success.
    \item \texttt{Lift}: The goal is to grasp a cube and lift it above a height threshold. A top-down grasp usually suffices, but the cube pose does not specify which local axis the gripper yaw should align with so that the fingers meet the cube faces, nor the hover and contact offsets. \tool{} explores candidate alignments and optimizes the offsets through execution.
    \item \texttt{NutAssemblyRound}: Only the nut's coordinate frame is observed. Which local axis points toward the handle is latent; a top-down grasp at the nut center closes on the empty through-hole. The gripper must instead grasp the handle at an offset along the handle axis and then seat the hole over the peg.
\end{itemize}

\begin{table}[h]
\small
\caption{Success rate on Robosuite (MuJoCo, OSC low-level control), tested over 5 seeds. Bold marks the highest mean success rate in each row.}
\label{tab:robosuite}
\vspace{5pt}
\centering
\adjustbox{max width=0.99\textwidth}{
\begin{tabular}{l|c|cccc}
    \toprule
    \textbf{Task} & \textbf{\tool{}} & \textbf{CaP} & \textbf{AlphaEvolve} & \textbf{EOH} & \textbf{MLES} \\
    \midrule
    Door & $\mathbf{0.96} \pm 0.04$ & $0.20 \pm 0.14$ & $0.61 \pm 0.15$ & $0.83 \pm 0.09$ & $0.78 \pm 0.18$ \\
    Lift & $\mathbf{0.94} \pm 0.04$ & $0.89 \pm 0.08$ & $0.89 \pm 0.14$ & $0.90 \pm 0.12$ & $0.67 \pm 0.09$ \\
    NutAssemblyRound & $\mathbf{0.70} \pm 0.12$ & $0.14 \pm 0.10$ & $0.22 \pm 0.17$ & $0.38 \pm 0.22$ & $0.27 \pm 0.24$ \\
    \midrule
    \textbf{Average} & $\mathbf{0.87}$ & $0.41$ & $0.57$ & $0.70$ & $0.57$ \\
    \bottomrule
\end{tabular}
}
\end{table}

Table~\ref{tab:robosuite} shows that \tool{} achieves the highest mean success rate on all three tasks. Its advantage over the strongest baseline is larger on \texttt{Door} and \texttt{NutAssemblyRound}, where choosing the hinge motion or handle axis is critical, than on \texttt{Lift}, where a default top-down grasp usually succeeds. These results support the benefit of resolving geometric ambiguity through execution in a second simulator.

\subsection{Per-Task Compute Budget}
\label{subsec:compute}

Table~\ref{tab:compute} consolidates the per-task budget of \tool{}, derived from the hyperparameters in Table~\ref{tab:hyperparameters} and the runtimes in Table~\ref{tab:runtime} and averaged over tasks and seeds. Stages~1--2 (ambiguity identification, hypothesis branching, and anticipatory planning) require only a handful of LLM calls and no rollouts. Stages~3--4 generate $n = 6$ policies per hypothesis (36 programs for a typical task), each optimized with 100 TPE trials of 20 rollouts. Stage~5 runs $K = 5$ evolution rounds, each refining the top $t = 5$ policies into $l = 2$ variants, i.e., 50 additional programs optimized with the same per-program budget.

\begin{table}[h]
\small
\caption{Average per-task budget of \tool{} (LLM calls, generated programs, TPE trials, environment rollouts, and wall-clock time), broken down by stage.}
\label{tab:compute}
\vspace{5pt}
\centering
\adjustbox{max width=0.99\textwidth}{
\begin{tabular}{l|rrrrr}
    \toprule
    \textbf{Stage (per task)} & \textbf{LLM calls} & \textbf{Programs} & \textbf{Trials} & \textbf{Rollouts} & \textbf{Wall-clock} \\
    \midrule
    Hypothesis enumeration + anticipatory planning & $\sim$7  & --- & ---   & ---     & --- \\
    Initial generation + parallel TPE              & $\sim$36 & 36  & 3{,}600 & 72{,}000  & $\sim$10\,h \\
    Hypothesis-guided evolution ($K{=}5$, $t{=}5$, $l{=}2$) & $\sim$50 & 50  & 5{,}000 & 100{,}000 & $\sim$48\,h \\
    \midrule
    \textbf{Total} & $\sim$\textbf{93} & \textbf{86} & \textbf{8{,}600} & \textbf{172{,}000} & $\sim$\textbf{58\,h} \\
    \bottomrule
\end{tabular}
}
\end{table}

Table~\ref{tab:search-budget} compares this budget with the baselines on the 18 RLBench tasks of Table~\ref{tab:main_results}. Each baseline receives the same total number of generated programs and environment rollouts as \tool{} (Full), while \tool{} (w/o Evol.) uses only the budget of Stages~1--4. Under the same program budget, the evolutionary baselines take 238 to 277 hours per task, compared with 58 hours for \tool{} (Full), because \tool{} optimizes its hypothesis-conditioned programs in parallel. Wall-clock times for all methods by task category are reported in Appendix~\ref{Sec:runtime}.

\begin{table}[h]
\small
\caption{Average per-task search budget of each method on the 18 RLBench tasks: generated programs, environment rollouts, and wall-clock hours.}
\label{tab:search-budget}
\vspace{5pt}
\centering
\adjustbox{max width=0.99\textwidth}{
\begin{tabular}{l|cc|cccc}
    \toprule
    \textbf{Budget} & \shortstack{\textbf{\tool} \\ \textbf{(Full)}} & \shortstack{\textbf{\tool} \\ \textbf{(w/o Evol.)}} & \textbf{CaP} & \textbf{AlphaEvolve} & \textbf{EOH} & \textbf{MLES} \\
    \midrule
    Generated programs & 86 & 36 & 86 & 86 & 86 & 86 \\
    Environment rollouts & 172K & 72K & 172K & 172K & 172K & 172K \\
    Wall-clock hours & 58 & 10 & 10 & 238 & 277 & 246 \\
    \bottomrule
\end{tabular}
}
\end{table}

\subsection{Hypothesis-Space Coverage and the Role of Evolution}
\label{subsec:hypothesis-coverage}

\textbf{The hypothesis space is proposed and refined, not hand-specified.}
The hypotheses are not written by hand. Given the task instruction and the sparse observation interface, the LLM identifies the directional ambiguities of the task and proposes candidate object-centric interpretations (Section~\ref{Sec:Method}), so the size of $\mathcal{H}_{\text{sem}}$ adapts to the task. During evolution, execution feedback can motivate changes to geometric assumptions, control logic, and parameterization (for example, adding lateral- and back-offset parameters on \texttt{Hockey}, or replacing an incorrect handle axis on \texttt{NutAssemblyRound} in Appendix~\ref{subsec:revision-traces}). Such revisions can improve policies whose initial assumptions were unhelpful, but recovery from missing hypotheses is not guaranteed. In the \texttt{NutAssemblyRound} case of Appendix~\ref{subsec:revision-traces}, where the correct interpretation was removed from the initial hypothesis set, evolution recovered it from execution feedback and raised the held-out success rate from $0.48$ to $0.72$. The same prompt templates, pipeline, and hyperparameters are used unchanged across all 18 RLBench tasks; each task's ambiguities, hypotheses, parameters, and parameter ranges are generated automatically.

\textbf{Coverage and excess hypotheses.}
We manually inspected the initial hypothesis space proposed for every evaluated task and found that it contained the correct interpretation in all of them. This observation concerns proposal coverage; it does not establish that the selected policy uses that interpretation or recovers physical parameter values. The execution-based filtering of Eq.~\eqref{eq:selection} ranks candidate policies by task success. Additional hypotheses increase exploration but also consume search resources, so their value depends on the search budget and the quality of the resulting programs.

\textbf{Evolution is complementary, not the source of the gain.}
The component ablation in Table~\ref{tab:ablation} isolates what drives the improvement: removing semantic hypothesis branching lowers the average success rate over nine tasks from $0.82$ to $0.46$ (e.g., from $0.90$ to $0.53$ on \texttt{OpenDrawer} and from $0.74$ to $0.33$ on \texttt{BlockPyramid}), and removing physical-parameter identification lowers it to $0.66$. These ablations support the contribution of both explicit geometric branching and planning-informed parameterization to policy search. The evolution stage plays a complementary, secondary role: removing it lowers the average success rate in Table~\ref{tab:main_results} from $0.71$ to $0.65$, which still leaves \tool{} far above every fully evolved baseline (whose averages range from $0.27$ to $0.34$). Its benefit is largest on the harder long-horizon and tool-use tasks (\texttt{BlockPyramid} $0.62 \to 0.74$, \texttt{Hockey} $0.62 \to 0.76$) and negligible where the task is already nearly solved (\texttt{OpenDrawer} $0.88 \to 0.90$). These results indicate that evolutionary refinement complements the candidates produced by geometry-conditioned search.

\subsection{Revision Traces and Failure Analysis}
\label{subsec:revision-traces}

Evolution can change the geometric hypothesis of a policy, its parameters, or its control logic. We trace two revisions from our runs, one changing the hypothesis and one changing parameters and control logic, and then analyze the failures of the two RLBench tasks with the lowest success rates.

\textbf{Revising a geometric hypothesis (\texttt{NutAssemblyRound}).} To test recovery directly, we reduced the number of initial hypotheses for this task so that the correct interpretation, in which the handle lies along the nut's local $+x$ axis, was not contained in the initial hypothesis set. The parent policy, the best candidate under this reduced set, assumed that the nut handle lies along the nut's local $+z$ axis (\texttt{local\_handle\_dir = [0, 0, 1]}), whereas in the Robosuite model the handle lies along local $+x$. The policy therefore closed the gripper on the ring near the nut center and, after parameter optimization, reached a success rate of $0.50$ on the optimization set ($0.48$ on held-out episodes). The LLM received the policy code, its generation prompt, this success rate, and the final frame of a failed execution. The revised policy replaced the $+z$ assumption with $+x$, an interpretation that no initial hypothesis contained, and grasps the handle at an offset along this axis. It also added a grasp check with retry and new grasp-offset parameters, which TPE then tuned. The success rate rose to $0.76$ on the optimization set and to $0.72$ on held-out episodes.

\textbf{Revising parameters and control logic (\texttt{OpenWashingMachine}).} The parent policy (success rate $0.28$) assumed a door-axis and handle-side hypothesis that the revision kept. The revision changed three parts of the program. (i) Parameters: all five tuned parameters are clamped to explicit bounds before use (e.g., \texttt{handle\_offset\_x} is taken as its absolute value and clamped to $[0.02, 0.20]$\,m), and four TPE search ranges were revised, e.g., \texttt{handle\_offset\_z} from $[0, 0.20]$ to $[0, 0.25]$\,m, \texttt{pull\_distance} from $[0.1, 0.8]$ to $[0, 0.3]$ m and \texttt{lateral\_allowance} from $[0, 0.10]$ to $[0, 0.12]$\,m. (ii) Approach and grasp: the policy re-reads the door pose before the approach, projects the handle offset onto the approach axis, and approaches in 6 steps instead of 8 with a pre-grasp point 1\,cm higher. It closes the gripper over 3 steps instead of 2 after a 1.5\,cm forward contact and backs off 1\,cm before pulling. (iii) Pulling: the parent pulled for a fixed 12 steps along door directions computed once at the start. The revised policy re-reads the door pose at every pull step and updates both the pull direction (door local $-y$) and the lateral direction along the hinge arc (door local $+x$). After re-tuning, the selected \texttt{pre\_grasp\_distance} and \texttt{pull\_distance} changed from $0.29$\,m and $0.41$\,m to $0.10$\,m and $0.085$\,m, and the success rate rose from $0.28$ to $0.46$.

\textbf{Failure analysis.} On \texttt{PutUmbrellaInUmbrellaStand}, most failures occur before insertion, while the grasped umbrella is lifted and transported. The umbrella is long and the rim of the stand is high, so the required clearance often leads to end-effector targets outside the reachable workspace or without a collision-free path. A second source is in-hand pose drift: the umbrella rotates in the gripper during lifting, and an insertion pose computed from its initial orientation no longer aligns with the narrow opening of the stand. In both cases the hypothesis about the umbrella axis is typically correct, and the failure lies in long-horizon execution. On \texttt{OpenWashingMachine}, success requires a precise grasp of a small handle and a pull that follows the opening arc of the door. The dominant failure of the initial policies is pulling along a direction computed once from the initial door pose, so the gripper slips off the handle or stalls against the hinge constraint as the door rotates. The revision traced above addresses this failure by re-reading the door pose at every pull step.

\FloatBarrier
\section{Runtime}
\label{Sec:runtime}

All experiments and policy generation pipelines were executed on a 8$\times$
A100 server equipped with dual AMD EPYC 7513 32-Core Processors (128 logical threads, up to 3.68 GHz).

Table~\ref{tab:runtime} details the computational time required for our \tool{} framework compared to the baselines. For our method, we decompose the total runtime into the time consumed by the initial policy generation alongside the Parallelized Black-Box Parameter Optimization phase, and the time consumed by the subsequent Hypothesis-Guided Program Evolution phase. For all evolve baselines (AlphaEvolve, EOH, MLES), we utilize three parallel evaluators. To ensure a fair comparison, the runtime for all baseline methods is measured under the exact same total policy sample budget as our full framework (including the evolution steps).

\begin{table}[H]
  \caption{Average runtime comparison across different task categories. For \tool{}, the total time is broken down into the Policy Generation + Parameter Optimization phase, and the Evolution phase. All baseline times are evaluated under the same total policy sample budget. All values are in hours.}
  \label{tab:runtime}
  \centering
  \adjustbox{max width=0.99\textwidth}{
  \begin{tabular}{l|ccc|cccc}
    \toprule
    \multirow{2}{*}{\textbf{Task Category}} & \multicolumn{3}{c|}{\textbf{\tool{} (Ours)}} & \multicolumn{4}{c}{\textbf{Baselines Total Time}} \\
    \cmidrule(lr){2-4} \cmidrule(lr){5-8}
    & \textbf{Gen. \& Opt. Phase} & \textbf{Evol. Phase} & \textbf{Total Time} & \textbf{CaP} & \textbf{EOH} & \textbf{AlphaEvolve} & \textbf{MLES} \\
    \midrule
    Single Fixed-Object & 8 & 40 & 48 & 8 & 229 & 189 & 190\\
    Long-Horizon Placement &12 & 60 & 72 & 12 & 344 & 306 & 316 \\
    Precise Manipulation & 10 & 45 & 55 & 10 & 257 & 220 & 232 \\
    \midrule
    \textbf{Average Overall} & \textbf{10} & \textbf{48.33} & \textbf{58.33} & \textbf{10} & \textbf{276.67} & \textbf{238.33} & \textbf{246} \\
    \bottomrule
  \end{tabular}
  }
\end{table}

\section{Hyperparameters}
\label{Sec:hyperparameters}

The hyperparameters utilized within our framework are consistent across all 18 RLBench tasks to ensure standardized evaluation. Table~\ref{tab:hyperparameters} lists the specific settings used for the LLM API, the Policy Generation, the Parallelized Physical Parameter Optimization (via Optuna), and the Hypothesis-Guided Program Evolution loop.

We utilized the \texttt{gpt-5-mini} model for all generation and reasoning steps, maintaining the default generation temperature to encourage creative hypothesis branching while relying on downstream optimization to filter out invalid logic.

\begin{table}[H]
  \caption{Hyperparameter configurations for \tool{}.}
  \label{tab:hyperparameters}
  \centering
  \begin{tabular}{ll}
    \toprule
    \textbf{Hyperparameter} & \textbf{Value} \\
    \midrule
    \multicolumn{2}{c}{\textit{LLM Settings}} \\
    \midrule
    Model & \texttt{gpt-5-mini} \\
    Temperature & 1.0 (API Default) \\
    \midrule
    \multicolumn{2}{c}{\textit{Generation \& Optimization (Optuna TPE)}} \\
    \midrule
    Candidate policies generated per discrete hypothesis $n$ & 6 \\
    Optuna TPE search trials & 100 \\
    Evaluation rollouts per trial (Optimization Metric) & 20 \\
    \midrule
    \multicolumn{2}{c}{\textit{Hypothesis-Guided Program Evolution}} \\
    \midrule
    Total evolution rounds $K$ & 5 \\
    Top policies selected per round $t$ & 5 \\
    Refined policies generated from per selected policy $l$ & 2 \\
    \bottomrule
  \end{tabular}
\end{table}

\FloatBarrier
\section{Prompts}
\label{sec:prompts}

\tool{} uses five interconnected prompts to identify task-relevant geometric ambiguities, construct hypothesis branches, plan execution and identify parameters, generate policies, and guide refinement from execution feedback. The task description and observation interface guide which relationships require hypotheses and how they are represented. The templates below illustrate local-frame reasoning when 6D object poses are available; Appendix~\ref{subsec:perception-world-hypotheses} illustrates world-frame hypotheses when OBB orientation is unreliable. These are applications of the same synthesis procedure: hypotheses and parameterizations structure the program search space, and execution feedback guides its refinement.

\subsection{Identify Important Geometric Ambiguities}
\label{subsec:prompt-identify}

\begin{tcolorbox}[colback=gray!10, colframe=black, title=\textbf{Prompt - Identify Important Geometric Ambiguities}, fonttitle=\bfseries, breakable]

\textbf{Role:} You are a robotic manipulation expert. \\

Given:\\

\textbf{1. Robotic task brief description}\\

\textbf{2. Observation and action space information of this task} \\

\textbf{Your task:}\\

Since all quaternions in this environment are given in (qx, qy, qz, qw) format representing the rotation of the object’s local frame relative to the world frame, 
and all provided poses are expressed in the world frame, how to get the correct local frame is essential when computing the correct gripper orientation or calculating points along the object’s specific direction in its local coordinate frame.\\

First, you need to identify which specific directional information within an object's local frame is most critical for successfully completing the task. For instance, if the objective is to slide the front left door of a cabinet, it is absolutely vital to determine which axis within the cabinet's local frame corresponds to the front direction to help calculating the approach direction and quaternion of the gripper. \\

- Identify the most critical directional property (or properties) like "the object\_A front direction". 

- The proposed directional property should be important for calculating the target end-effector pose or relative position from the object center.

- Extract ONLY the core descriptive phrase of the direction. Do not assign it to any specific axis (like x, y, z), as we will generate all possible axis candidates later.\\

\textbf{Example Output:}\\

["the cabinet front direction to approach", "the cabinet sliding right direction"]

\end{tcolorbox}

\subsection{Hypothesis Branching}
\label{subsec:prompt-hypothesis}

\begin{tcolorbox}[colback=gray!10, colframe=black, title=\textbf{Prompt - Hypothesis Branching}, fonttitle=\bfseries, breakable]

\textbf{Role:} You are a robotic manipulation expert. \\

Given:\\

\textbf{1. Robotic task brief description}\\

\textbf{2. Observation and action space information of this task} \\

\textbf{3. Geometric ambiguities} \\

\textbf{Your task:}\\

Please first carefully analyze the task description, observation and action space information. The geometric ambiguities is the most important information needed to finish the task. Please generate candidate interpretations that cover all possible combinations of these geometric ambiguities.\\

- For each geometric ambiguity, infer the set of possible candidate assignments implied by the text.

- Compute the Cartesian product of all candidate assignments.

- For each combination, write a clear paragraph describing that full interpretation.

- Each paragraph must explicitly resolve all geometric ambiguities.

- Return the results as a Python list of strings.\\

\textbf{Example Output:}\\

["Local frame axis +x represents the cabinet front direction, and local frame axis +y represents the cabinet right sliding direction", "Local frame axis +x represents the cabinet front direction, and local frame axis -y represents the cabinet right sliding direction", ...]

\end{tcolorbox}

\subsection{Anticipatory Planning and Identify Parameter Ambiguities}
\label{subsec:prompt-anticipatory}

\begin{tcolorbox}[colback=gray!10, colframe=black, title=\textbf{Prompt - Anticipatory Planning and Identify Parameter Ambiguities}, fonttitle=\bfseries, breakable]

\textbf{Role:} You are a robotic manipulation expert. \\

Given:\\

\textbf{1. Robotic task brief description}\\

\textbf{2. Observation and action space information of this task} \\

\textbf{3. Candidate interpretation of geometric ambiguities}\\

\textbf{Your task:}\\

Please first carefully analyze task description, observation and action space information and the candidate interpretation of geometric ambiguities, thinking about scenarios that could lead to task failure. Make the robotic task description details more concise to assure task success. Then, generate the following two items to help policy function generation: 1. an improved task description to avoid potential failures and help defining the policy parameters. 2. a physically executable plan that could successfully complete the task.\\

1. The "improved\_task\_description" must be a dictionary containing two key-value pairs:\\

- "task\_description": A lightly modified version of the original task\_description. keep the overall structure and most wording of the original description. But add the candidate interpretation of geometric ambiguities to the task description. Besides, please include practical guidance on how to perform the task successfully and how to avoid task failure based on the analysis of the new task description which is enhanced with the interpretation of geometric ambiguities.\\

- "policy\_parameters\_instructions": A description of parameters representing ambiguous environmental quantities needed for task execution and policy generation. These parameters should describe important continuous properties in the environment for the task execution (e.g., object length, distance between key points, relative offsets, object height, container opening width, etc.). DO NOT include discrete variables or categorical states. Do not include meaningless parameters that are not critical to the success of the task. The value should be a short natural language description explaining what continuous parameters should be needed to successfully execute the task.\\

2. The plan should include several substeps to finish the task. Return the plan as a python list and each element of the python list must be a dictionary with exactly one key-value pair:\\

- Key: substep name  

- Value: one-sentence description of the guidance for execution

Requirements for the plan substeps:\\

- Every substep must be physically executable and only use the action space to be executed.

- Avoid meaningless substeps. Only include necessary steps to complete the task.

- Do not include "Begin of task", "End of task", or observation/verification-only substeps.

- Each substep should clearly describe the guidance for execution.\\

\textbf{Example Output:}\\

improved\_task\_description = \{"task\_description": "In this task, ...",

    "policy\_parameters\_instructions": "The length between partA of Object1 and partB of Object1 should be added as a continuous parameter for policy generation because ..."

\}\\

plan=[\{"Rotate gripper": "The target quaternion should calculated by ... to ensure the gripper approaches ObjectA from the correct direction."\},

    \{"Move gripper to ObjectA": "The target position and orientation should be set to position the gripper in front of ObjectA with a certain distance offset and the gripper is toward ObjectA."\},

    \{"Grasp ObjectA": "Close the gripper to grasp ObjectA"\},
    ...]

\end{tcolorbox}

\subsection{Policy Generation}
\label{subsec:prompt-policy}

\begin{tcolorbox}[colback=gray!10, colframe=black, title=\textbf{Prompt - Policy Generation}, fonttitle=\bfseries, breakable]

\textbf{Role:} You are a robotic manipulation expert. \\

Given:\\

\textbf{1. Improved robotic task description and policy\_parameters\_instructions}\\

\textbf{2. Observation and action space information of this task} \\

\textbf{3. Anticipatory plan guide for task execution} \\

\textbf{Your task:}\\

Please first carefully analyze the task description and observation and action space information. You need to design a Policy function to complete this task.
Please return the contents of a Python file. I will extract and save it as an actual Python file. In your output, you must use the markers “python file begin:” and “python file end” to delimit the Python file content.\\

The Python file must include:

1.All required imports.

2.A Python function called Policy that implements the task.

3.A dictionary called policy\_info which contains: Default parameter values (all floats) and recommended parameter ranges.\\

Note:\\

- The input of the policy function should be the env, and all parameters you defined.

- You must complete the whole task within 50 steps(env.step(action)), you must ensure that all stages in your function are completed within the finite number of steps. So please limit the maximum number of steps for each stage.

- You can should use "\_, \_, done, \_ = env.step(action)" for each step. You must use "positions = env.get\_object\_positions()" to access the current pose or position information of objects. 

- The output of the policy function should be 'done'. If any 'done' is true at any intermediate step, task execution terminates immediately.

- You should carefully read the policy\_parameters\_instructions to define the parameters of the policy function.\\

\textbf{Example output}:\\

python file begin:\\

import numpy as np\\

def Policy(env, a=0.08, b=0.02, …):\\

    \hspace{1em} positions = env.get\_object\_positions()\\

    \hspace{1em}===========Your Execution===========

    \hspace{1em}...\\

    \hspace{1em}return\\

policy\_info = \{"parameters":\{'a': 0.08, 'b': 0.02, ...\},

    \hspace{6em}"parameters\_range":\{'a': (0, 0.1), 'b': (-0.1, 0.1), ...\}
    \}\\

python file end

\end{tcolorbox}

\subsection{Evolution Guidance}
\label{subsec:prompt-evolution}

\begin{tcolorbox}[colback=gray!10, colframe=black, title=\textbf{Prompt - Evolution Guidance}, fonttitle=\bfseries, breakable]

\textbf{Role:} You are a robotic manipulation expert. \\

Given:\\

\textbf{1. Old policy function code}\\

\textbf{2. Prompt used for generating old policy function}\\

\textbf{3. Evaluation success rate} \\

\textbf{Your task:}\\

You are given a policy function for a specific robotic task. There is a failed case in the evaluation, and the final frame image is attached. The attached image shows the final state of the environment after the policy execution.\\

 - Carefully analyze the old policy code and the execution result (especially the final frame image).

 - Identify why the policy failed and how it can be improved(by modifying the policy logic or parameters representing environmental ambiguities).

 - Design an improved policy function to complete the task, strictly following the original requirements and format in the prompt used for generating old policy function.

\end{tcolorbox}

\subsection{Example Policy Function}
\label{subsec:hockey_policy}

\begin{figure}[htbp]
    \centering
    \includegraphics[width=0.75\textwidth]{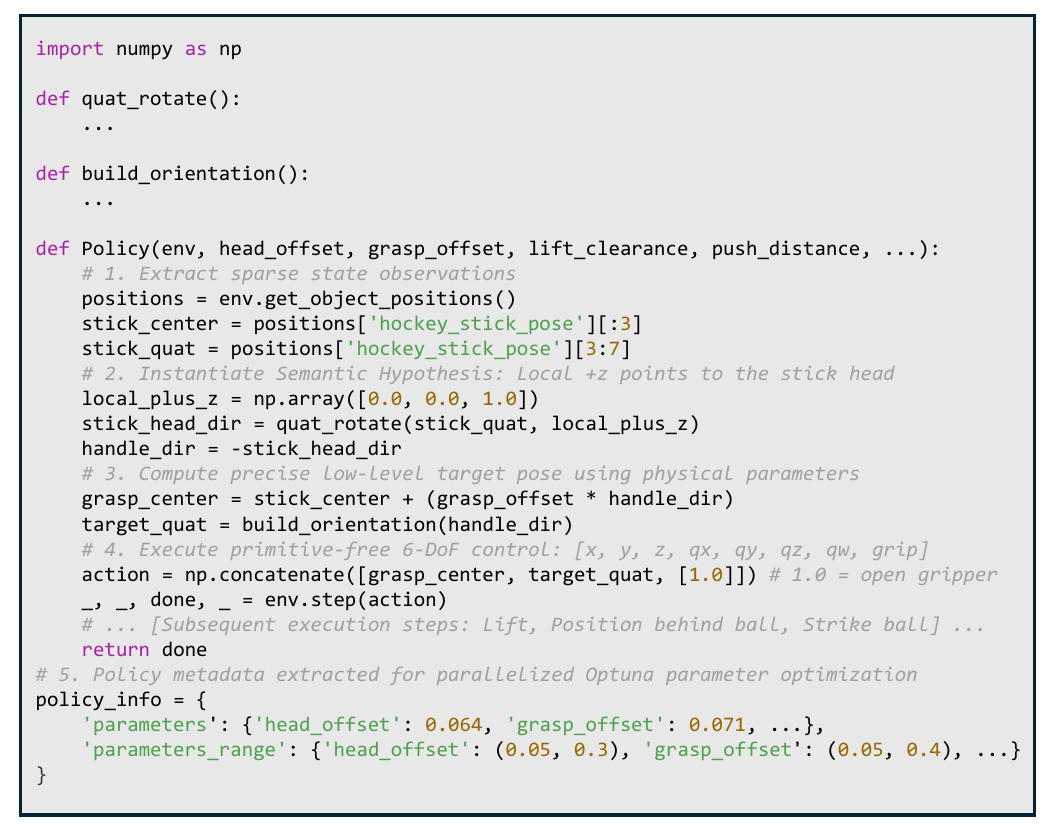}
    \caption{A simplified illustration of the policy structure generated by \tool{} for the Hockey task. The policy explicitly defines the semantic geometric hypothesis and utilizes tunable ambiguous parameters for precise 6-DoF control.}
    \label{fig:example_policy}
\end{figure}

Figure~\ref{fig:example_policy} illustrates the policy structure generated by \tool{} for the Hockey task. Helper functions such as \texttt{quat\_rotate} and \texttt{build\_orientation} are also synthesized by the LLM and are omitted from the simplified illustration. Listing~\ref{lst:hockey_policy} provides the full example policy code.

\FloatBarrier

\begin{lstlisting}[language=Python, linewidth=\linewidth, caption={A full example policy code for Hockey task generated by \tool{}}, label={lst:hockey_policy}]
import numpy as np
import math

# ---------------------------
# Quaternion / geometry utils
# ---------------------------
def normalize(v, eps=1e-8):
    v = np.array(v, dtype=float)
    n = np.linalg.norm(v)
    if n < eps:
        return v * 0.0
    return v / n

def quat_mul(q1, q2):
    x1, y1, z1, w1 = q1
    x2, y2, z2, w2 = q2
    x = w1*x2 + x1*w2 + y1*z2 - z1*y2
    y = w1*y2 - x1*z2 + y1*w2 + z1*x2
    z = w1*z2 + x1*y2 - y1*x2 + z1*w2
    w = w1*w2 - x1*x2 - y1*y2 - z1*z2
    return np.array([x, y, z, w], dtype=float)

def quat_conjugate(q):
    q = np.array(q, dtype=float)
    return np.array([-q[0], -q[1], -q[2], q[3]], dtype=float)

def quat_rotate(q, v):
    # rotate vector v (3,) by quaternion q (qx,qy,qz,qw)
    qv = np.array([v[0], v[1], v[2], 0.0], dtype=float)
    return quat_mul(quat_mul(q, qv), quat_conjugate(q))[:3]

def matrix_to_quat(m):
    # m is 3x3 rotation matrix, convert to quaternion (qx,qy,qz,qw)
    trace = m[0,0] + m[1,1] + m[2,2]
    if trace > 0.0:
        s = 0.5 / math.sqrt(trace + 1.0)
        w = 0.25 / s
        x = (m[2,1] - m[1,2]) * s
        y = (m[0,2] - m[2,0]) * s
        z = (m[1,0] - m[0,1]) * s
    else:
        if (m[0,0] > m[1,1]) and (m[0,0] > m[2,2]):
            s = 2.0 * math.sqrt(1.0 + m[0,0] - m[1,1] - m[2,2])
            w = (m[2,1] - m[1,2]) / s
            x = 0.25 * s
            y = (m[0,1] + m[1,0]) / s
            z = (m[0,2] + m[2,0]) / s
        elif m[1,1] > m[2,2]:
            s = 2.0 * math.sqrt(1.0 + m[1,1] - m[0,0] - m[2,2])
            w = (m[0,2] - m[2,0]) / s
            x = (m[0,1] + m[1,0]) / s
            y = 0.25 * s
            z = (m[1,2] + m[2,1]) / s
        else:
            s = 2.0 * math.sqrt(1.0 + m[2,2] - m[0,0] - m[1,1])
            w = (m[1,0] - m[0,1]) / s
            x = (m[0,2] + m[2,0]) / s
            y = (m[1,2] + m[2,1]) / s
            z = 0.25 * s
    q = np.array([x, y, z, w], dtype=float)
    q /= (np.linalg.norm(q) + 1e-12)
    return q

def build_quat_from_axes(x_axis, y_axis, z_axis):
    # Columns are x,y,z axes of the target frame expressed in world frame.
    x = normalize(x_axis)
    z = normalize(z_axis)
    # Make x orthogonal to z
    x = normalize(x - np.dot(x, z) * z)
    y = normalize(np.cross(z, x))
    R = np.zeros((3,3), dtype=float)
    R[:,0] = x
    R[:,1] = y
    R[:,2] = z
    return matrix_to_quat(R)

# ---------------------------
# Policy
# ---------------------------
def Policy(env,
           stick_head_offset=0.25,
           stick_shaft_diameter=0.03,
           ball_radius=0.03,
           pregrasp_height=0.18,
           grasp_offset_along_handle=0.06,
           lateral_offset=0.02,
           lift_height=0.12,
           head_clearance=0.02,
           back_offset=0.03,
           push_distance=0.6):
    """
    Robust policy to pick the hockey stick by the handle (away from head), orient the stick
    so the head points horizontally toward the ball, and push the ball into the goal.
    """
    # sanitize parameters
    stick_head_offset = float(max(0.01, stick_head_offset))
    stick_shaft_diameter = float(max(0.005, stick_shaft_diameter))
    ball_radius = float(max(0.005, ball_radius))
    pregrasp_height = float(max(0.02, pregrasp_height))
    grasp_offset_along_handle = float(max(0.0, grasp_offset_along_handle))
    lateral_offset = float(max(0.0, lateral_offset))
    lift_height = float(max(0.01, lift_height))
    head_clearance = float(max(0.001, head_clearance))
    back_offset = float(max(0.0, back_offset))
    push_distance = float(max(0.02, push_distance))

    def do_step(action):
        _, _, done, _ = env.step(action)
        return done

    # Read initial positions
    positions = env.get_object_positions()
    stick_pose = np.array(positions['hockey_stick_pose'], dtype=float)
    stick_pos = stick_pose[0:3].copy()
    stick_q = stick_pose[3:7].copy()
    ball_pos = np.array(positions['hockey_ball_pos'], dtype=float)
    goal_pos = np.array(positions['hockey_goal_pos'], dtype=float)

    # compute stick long axis in world (local +z rotated by stick quaternion)
    stick_dir = normalize(quat_rotate(stick_q, np.array([0.0, 0.0, 1.0])))

    # compute head world position and handle end position
    head_world = stick_pos + stick_dir * stick_head_offset
    handle_end = stick_pos - stick_dir * stick_head_offset  # approximate other end

    # choose grasp point a little in from handle end toward center
    grasp_point = handle_end + stick_dir * grasp_offset_along_handle

    # Build initial gripper orientation: gripper +z points down (approach),
    # set gripper +x to be horizontal and roughly along stick's horizontal projection,
    # so jaws close around shaft (perpendicular to stick axis).
    desired_z = np.array([0.0, 0.0, -1.0])
    stick_horiz = stick_dir.copy()
    stick_horiz[2] = 0.0
    if np.linalg.norm(stick_horiz) < 1e-3:
        desired_x = np.array([1.0, 0.0, 0.0])
    else:
        desired_x = normalize(stick_horiz)
    desired_y = normalize(np.cross(desired_z, desired_x))
    grip_quat = build_quat_from_axes(desired_x, desired_y, desired_z)

    # compute gripper axes
    grip_x = quat_rotate(grip_quat, np.array([1.0, 0.0, 0.0]))
    grip_y = quat_rotate(grip_quat, np.array([0.0, 1.0, 0.0]))
    grip_z = quat_rotate(grip_quat, np.array([0.0, 0.0, 1.0]))

    # choose lateral offset direction that moves AWAY from the head to avoid collisions
    head_vec = head_world - grasp_point
    # project head_vec onto grip_y to determine sign
    sign = 1.0 if np.dot(head_vec, grip_y) >= 0.0 else -1.0
    lateral_dir = -sign * grip_y  # move opposite direction of head projection

    # Pre-grasp pose: above the grasp point, slightly back along negative gripper x to avoid head collision
    pregrasp_pos = grasp_point - grip_z * pregrasp_height + lateral_dir * lateral_offset - grip_x * back_offset
    action = np.concatenate([pregrasp_pos, grip_quat, np.array([1.0])])
    done = do_step(action)
    if done: return done

    # Approach: move closer along gripper +z while keeping lateral/back offset
    shaft_radius = stick_shaft_diameter / 2.0
    approach_clearance = max(0.004, shaft_radius * 0.6)
    approach_pos = grasp_point - grip_z * approach_clearance + lateral_dir * lateral_offset - grip_x * back_offset
    approach_pos[2] = max(approach_pos[2], grasp_point[2] + 0.002)
    action = np.concatenate([approach_pos, grip_quat, np.array([1.0])])
    done = do_step(action)
    if done: return done

    # Fine descend to grasp position (align z to shaft center)
    grasp_pos = grasp_point + lateral_dir * lateral_offset - grip_x * back_offset
    grasp_pos[2] = max(grasp_point[2], approach_pos[2] - 0.03)
    action = np.concatenate([grasp_pos, grip_quat, np.array([1.0])])
    done = do_step(action)
    if done: return done

    # Close gripper to grasp shaft
    action = np.concatenate([grasp_pos, grip_quat, np.array([-1.0])])
    done = do_step(action)
    if done: return done

    # Lift to clear the table
    gripper_pose = env.obs.gripper_pose
    gripper_pos = np.array(gripper_pose[0:3], dtype=float)
    lift_pos = gripper_pos + np.array([0.0, 0.0, lift_height])
    action = np.concatenate([lift_pos, grip_quat, np.array([-1.0])])
    done = do_step(action)
    if done: return done

    # Refresh object poses after grasp/lift
    positions = env.get_object_positions()
    stick_pose = np.array(positions['hockey_stick_pose'], dtype=float)
    stick_pos = stick_pose[0:3].copy()
    stick_q = stick_pose[3:7].copy()
    stick_dir = normalize(quat_rotate(stick_q, np.array([0.0, 0.0, 1.0])))

    # Determine which gripper axis corresponds to the stick's local +z
    gripper_pose = env.obs.gripper_pose
    cur_grip_quat = np.array(gripper_pose[3:7], dtype=float)
    g_x = quat_rotate(cur_grip_quat, np.array([1.0, 0.0, 0.0]))
    g_y = quat_rotate(cur_grip_quat, np.array([0.0, 1.0, 0.0]))
    g_z = quat_rotate(cur_grip_quat, np.array([0.0, 0.0, 1.0]))
    dots = [abs(np.dot(stick_dir, g_x)), abs(np.dot(stick_dir, g_y)), abs(np.dot(stick_dir, g_z))]
    axis_idx = int(np.argmax(dots))  # 0->x,1->y,2->z
    axis_signs = [np.dot(stick_dir, g_x), np.dot(stick_dir, g_y), np.dot(stick_dir, g_z)]
    axis_sign = np.sign(axis_signs[axis_idx]) if abs(axis_signs[axis_idx]) > 1e-6 else 1.0

    # Compute push direction (ball -> goal) projected to horizontal
    positions = env.get_object_positions()
    ball_pos = np.array(positions['hockey_ball_pos'], dtype=float)
    goal_pos = np.array(positions['hockey_goal_pos'], dtype=float)
    push_dir = goal_pos - ball_pos
    push_dir[2] = 0.0
    if np.linalg.norm(push_dir) < 1e-6:
        tmp = ball_pos - stick_pos
        tmp[2] = 0.0
        if np.linalg.norm(tmp) < 1e-6:
            push_dir = np.array([1.0, 0.0, 0.0])
        else:
            push_dir = normalize(tmp)
    else:
        push_dir = normalize(push_dir)

    desired_z2 = np.array([0.0, 0.0, -1.0])
    if axis_idx == 0:
        desired_x2 = axis_sign * push_dir
        desired_y2 = normalize(np.cross(desired_z2, desired_x2))
        grip_quat2 = build_quat_from_axes(desired_x2, desired_y2, desired_z2)
    elif axis_idx == 1:
        desired_y2 = axis_sign * push_dir
        desired_x2 = normalize(np.cross(desired_y2, desired_z2))
        grip_quat2 = build_quat_from_axes(desired_x2, desired_y2, desired_z2)
    else:
        desired_x2 = push_dir
        desired_y2 = normalize(np.cross(desired_z2, desired_x2))
        grip_quat2 = build_quat_from_axes(desired_x2, desired_y2, desired_z2)

    # Rotate gripper to new orientation in place
    gripper_pose = env.obs.gripper_pose
    gripper_pos = np.array(gripper_pose[0:3], dtype=float)
    action = np.concatenate([gripper_pos, grip_quat2, np.array([-1.0])])
    done = do_step(action)
    if done: return done

    # Small settle step
    positions = env.get_object_positions()
    stick_pose = np.array(positions['hockey_stick_pose'], dtype=float)
    stick_pos = stick_pose[0:3].copy()
    stick_q = stick_pose[3:7].copy()
    stick_dir = normalize(quat_rotate(stick_q, np.array([0.0, 0.0, 1.0])))

    grip_x2 = quat_rotate(grip_quat2, np.array([1.0, 0.0, 0.0]))
    grip_y2 = quat_rotate(grip_quat2, np.array([0.0, 1.0, 0.0]))
    grip_z2 = quat_rotate(grip_quat2, np.array([0.0, 0.0, 1.0]))

    head_world = stick_pos + stick_dir * stick_head_offset
    gripper_pose = env.obs.gripper_pose
    gripper_pos = np.array(gripper_pose[0:3], dtype=float)
    head_vec = head_world - gripper_pos

    if axis_idx == 0: grip_axis_vec = grip_x2
    elif axis_idx == 1: grip_axis_vec = grip_y2
    else: grip_axis_vec = grip_x2
    
    measured_head_offset = float(np.dot(head_vec, grip_axis_vec))
    measured_head_offset = float(max(0.01, min(abs(measured_head_offset), 1.0)))

    # Position gripper so stick head is just behind the ball
    positions = env.get_object_positions()
    ball_pos = np.array(positions['hockey_ball_pos'], dtype=float)
    goal_pos = np.array(positions['hockey_goal_pos'], dtype=float)
    push_dir = goal_pos - ball_pos
    push_dir[2] = 0.0
    if np.linalg.norm(push_dir) < 1e-6:
        push_dir = normalize(np.array([1.0, 0.0, 0.0]))
    else:
        push_dir = normalize(push_dir)

    head_target_pos = ball_pos - push_dir * (ball_radius + 0.01)
    desired_head_z = ball_pos[2] + ball_radius + head_clearance
    gripper_target_pos = head_target_pos - grip_axis_vec * measured_head_offset
    gripper_target_pos[2] = desired_head_z

    action = np.concatenate([gripper_target_pos, grip_quat2, np.array([-1.0])])
    done = do_step(action)
    if done: return done

    # Pushing
    total_push = push_distance
    step_len = 0.04
    n_steps = int(max(1, math.ceil(total_push / step_len)))
    n_steps = min(n_steps, 15)
    per_step = (total_push / float(n_steps)) * push_dir

    cur_pos = gripper_target_pos.copy()
    for _ in range(n_steps):
        cur_pos = cur_pos + per_step
        cur_pos[2] = desired_head_z
        action = np.concatenate([cur_pos, grip_quat2, np.array([-1.0])])
        done = do_step(action)
        if done: return done
        positions = env.get_object_positions()
        ball_pos = np.array(positions['hockey_ball_pos'], dtype=float)
        goal_pos = np.array(positions['hockey_goal_pos'], dtype=float)
        if np.linalg.norm((goal_pos - ball_pos)[:2]) < 0.06:
            break

    # Retract and open
    gripper_pose = env.obs.gripper_pose
    gripper_pos = np.array(gripper_pose[0:3], dtype=float)
    retract_pos = gripper_pos + np.array([0.0, 0.0, lift_height])
    action = np.concatenate([retract_pos, grip_quat2, np.array([-1.0])])
    done = do_step(action)
    if done: return done

    action = np.concatenate([retract_pos, grip_quat2, np.array([1.0])])
    done = do_step(action)
    return done

# ---------------------------
# Policy Parameter Configurations
# ---------------------------

policy_info = {
    'parameters': {
        # Optimized parameters discovered after Optuna TPE search
        'back_offset': -0.00844181895408886,
        'ball_radius': -0.016330623709603705,
        'grasp_offset_along_handle': 0.06487959972631457,
        'head_clearance': -0.05114117627708561,
        'lateral_offset': 0.00640082184267126,
        'lift_height': 0.013446534590941334,
        'pregrasp_height': 0.2345345857512359,
        'push_distance': 1.227929796720189,
        'stick_head_offset': 0.18698448793380976,
        'stick_shaft_diameter': 0.027516680202429505
    }
}
\end{lstlisting}

\end{document}